\documentclass[10pt]{article}

\usepackage{preprint}

\usepackage{amsmath,amsfonts,amssymb,amsthm}
\usepackage{graphicx}
\usepackage[detect-weight=true]{siunitx}
\usepackage{booktabs}
\usepackage{multirow}
\usepackage{enumitem}
\usepackage[algo2e,ruled,vlined,linesnumbered]{algorithm2e}
\DontPrintSemicolon

\usepackage{tikz}
\usetikzlibrary{arrows.meta,decorations.pathreplacing,calc}
\usepackage{pgfplots,pgfplotstable}
\pgfplotsset{compat=1.18}
\usepgfplotslibrary{groupplots}
\usetikzlibrary{spy}
\usetikzlibrary{external}
\usepackage{figcolors}

\usepackage[numbers,sort&compress]{natbib}

\usepackage[colorlinks=true, linkcolor=red!60!black, citecolor=blue!60!black,
  urlcolor=magenta!70!black]{hyperref}
\usepackage[capitalize,nameinlink]{cleveref}

\usepackage{amsmath}
\usepackage{mathtools}
\usepackage{dsfont}
\usepackage{amssymb,stmaryrd}
\usepackage{xcolor}
\usepackage{glossaries-extra}
\usepackage{bbm}

\newcommand{\1}{\mathbbm{1}}

\newabbreviation{iid}{iid}{independent and identically distributed}
\newabbreviation{ula}{ULA}{unadjusted Langevin algorithm}
\newabbreviation{epll}{EPLL}{expected patch log-likelihood}
\newabbreviation{map}{MAP}{maximum a-posteriori estimator}
\newabbreviation{mmse}{MMSE}{minimium mean square estimator}
\newabbreviation{mri}{MRI}{magnetic resonance imaging}
\newabbreviation{mlp}{MLP}{multilayer perceptron}
\newabbreviation{mse}{MSE}{mean squared error}
\newabbreviation{cnn}{CNN}{convolutional neural network}
\newabbreviation{cpm}{CPM}{convex profile matching}
\newabbreviation{sm}{SM}{score matching}
\newabbreviation{psnr}{PSNR}{peak signal-to-noise ratio}
\newabbreviation{cg}{CG}{conjugate gradient method}
\newabbreviation{gd}{GD}{gradient descent}
\newabbreviation{id}{ID}{intrinsic dimension}
\newabbreviation{lid}{LID}{local intrinsic dimension}
\newabbreviation{sgd}{SGD}{stochastic gradient descent}
\newabbreviation{ema}{EMA}{exponential moving average}
\newabbreviation{ebm}{EBM}{energy-based model}
\newabbreviation{name}{DEM}{directional energy matching}
\newabbreviation{ml}{ML}{maximum likelihood}
\newabbreviation{mr}{MR}{magnetic resonance}
\newabbreviation{kde}{KDE}{kernel density estimate}
\newabbreviation{mala}{MALA}{metropolis-adjusted Langevin algorithm}
\newabbreviation{nn}{NN}{neural network}
\newabbreviation{vit}{ViT}{vision transformer}
\newabbreviation{mc}{MC}{Monte Carlo}
\newabbreviation{emma}{EMMA}{energy matching on manifolds through ambient perturbations}
\newabbreviation{tv}{TV}{total variation}

\numberwithin{equation}{section}

\DeclareMathOperator{\id}{id}

\DeclareMathOperator{\mrg}{rg}

\DeclareMathOperator{\KL}{KL}
\DeclareMathOperator{\trace}{tr}
\DeclareMathOperator*{\argmin}{argmin}

\DeclareMathOperator{\Cov}{Cov}
\DeclareMathOperator{\std}{std}

\newcommand{\doublehookrightarrow}%
{\DOTSB\lhook\joinrel\relbar\!\!\!\!\lhook\joinrel\rightarrow}

\newcommand{\longrightharpoonup}%
{\relbar\joinrel\rightharpoonup}

\newcommand{\conditionalcomma}[1]{\ifx#1\empty\else,\fi}

\newcommand{\E}{\mathbb{E}}
\newcommand{\R}{\mathbb{R}}

\newcommand{\abs}[1]{{|{#1}|}}

\newcommand{\dd}{\,\mathrm{d}}

\newcommand{\range}[1]{\mrg({#1})}

\newcommand{\data}{{\mathrm{data}}}

\newcommand{\Ec}{\mathcal{E}}
\newcommand{\Mc}{\mathcal{M}}
\newcommand{\Lc}{\mathcal{L}}
\newcommand{\Jc}{\mathcal{J}}

\newcommand{\Pc}{\mathcal{P}}

\renewcommand{\exp}[1]{\mathrm{exp}\left( #1 \right)}

\usepackage{xspace}
\makeatletter
\DeclareRobustCommand\onedot{\futurelet\@let@token\@onedot}
\def\@onedot{\ifx\@let@token.\else.\null\fi\xspace}

\def\eg{\emph{e.g}\onedot} 
\def\ie{\emph{i.e}\onedot} 
\def\cf{\emph{c.f}\onedot} 
\def\etc{\emph{etc}\onedot}

\makeatother

\newcommand{\iid}{iid}
\renewcommand{\phi}{\varphi}
\renewcommand{\epsilon}{\varepsilon}

\newlength{\formulaindentwidth}

\newcommand{\sconv}{%
  \mathbin{%
    \vcenter{%
      \offinterlineskip
      \halign{##\cr
        \hfil$\square$\hfil\cr
        \noalign{\kern-0.9ex}
        \hfil$\ast$\hfil\cr
      }%
    }%
  }%
}

\newcommand{\hull}{\mathrm{span}}

\newcommand{\Oc}{\mathcal{O}}
\newcommand{\SM}{\mathrm{SM}}

\newcommand{\vol}{\mathrm{vol}}

\newcommand{\inner}[2]{\left\langle #1, #2\right\rangle}
\newcommand{\2}{\mathrm{II}}

\newcommand{\expM}[2]{\mathrm{exp}_{#1}\left(#2\right)}

\newcommand{\proj}{\pi_\Mc}

\newcommand{\law}{\mathrm{law}}

\theoremstyle{plain}
\newtheorem{theorem}{Theorem}[section]
\newtheorem{proposition}[theorem]{Proposition}
\newtheorem{lemma}[theorem]{Lemma}
\newtheorem{corollary}[theorem]{Corollary}

\newtheorem{assumption}[theorem]{Assumption}
\theoremstyle{definition}

\newtheorem{example}[theorem]{Example}
\theoremstyle{remark}
\newtheorem{remark}[theorem]{Remark}

\crefname{assumption}{Assumption}{Assumptions}
\crefname{hypothesis}{Hypothesis}{Hypotheses}
\crefname{fact}{Fact}{Facts}
\crefname{claim}{Claim}{Claims}
\crefname{algocf}{Algorithm}{Algorithms}
\Crefname{algocf}{Algorithm}{Algorithms}
\crefformat{equation}{#2(#1)#3}
\crefrangeformat{equation}{#3(#1)#4--#5(#2)#6}
\crefmultiformat{equation}{#2(#1)#3}{ and~#2(#1)#3}{, #2(#1)#3}{, and~#2(#1)#3}
\Crefformat{equation}{Equation~#2(#1)#3}

\pgfplotsset{
  bw/.style={mark size=1.4pt, thick, error bars/.cd, y dir=both, y explicit,
             error bar style={thin}, error mark options={rotate=90, mark size=1.5pt}},
}

\title{EMMA: Energy Matching on Manifolds\\ through Ambient Perturbations}
\runningtitle{EMMA: Energy Matching on Manifolds}
\preprintnote{Preprint.}

\author{%
  Lukas Glaszner\thanks{Corresponding author.} \\
  Graz University of Technology\\
  \texttt{lukas.glaszner@tugraz.at} \\
  \And
  Andreas Habring\\
  Ecole polytechnique, IP Paris\\
  \texttt{andreas.habring@polytechnique.edu} \\
  \And
  Thomas Pock\\
  Graz University of Technology\\
  \texttt{thomas.pock@tugraz.at}\\
}

\hypersetup{
  pdftitle={EMMA: Energy Matching on Manifolds through Ambient Perturbations},
  pdfauthor={D. Doe, P. T. Frank, and J. E. Smith}
}

\begin{document}

\maketitle

\begin{abstract}
Contemporary learned priors for inverse imaging problems are typically defined implicitly through denoisers or score networks. In this work we propose a more explicit approach coined \textbf{E}nergy \textbf{M}atching on \textbf{M}anifolds through \textbf{A}mbient perturbations (EMMA); a simple method for learning an explicit energy-based prior $p(x) \propto \exp{-\Ec_\theta(x)}$ with $\Ec_\theta: \mathbb{R}^d \to \mathbb{R}$. The energy is trained to admit small values on the training data and to grow governed by a convex target profile when moving away from the data. The resulting objective resembles gradient-free score matching. We show that the training problem admits a closed-form solution, which converges to score matching in a certain limit for fully supported data as well as data living on a lower dimensional submanifold. Because $\Ec_\theta$ is an explicit energy, it can be used directly in variational reconstruction or sampling based inference and, in particular, allows for Metropolis Hastings correction contrary to methods learning only a score. We provide numerical experiments on toy examples as well as high-dimensional imaging problems (denoising, accelerated MRI).

\end{abstract}


\section{Introduction}
We are interested in energy-based modeling of data distributions. That is, given a set of $d$-dimensional \iid~training data $(x_i)_{i=1}^N\sim \mu_\data$, our goal is to learn an energy $\Ec_\theta:\R^d\to \R$, such that 
\begin{equation}
    \mu_\data(\dd x)\approx \mu_\theta(\dd x) \coloneqq \frac{1}{Z_\theta}\exp{-\Ec_\theta(x)}\dd x
\end{equation}
with normalization constant $Z_\theta = \int \exp{-\Ec_\theta(x)}\dd x$.
Methods for learning $\mu_\theta$ may be distinguished based on whether the they yield direct access to $\Ec_\theta$ or not. In the former case we will refer to such a method as learning an \emph{explicit prior}, in the latter case an \emph{implicit prior}. In other words, a prior is explicit if we have access to the log-density up to constant shifts, respectively, to the unnormalized density.\footnote{This terminology is is inspired by, but slightly deviates from~\cite{everink2025computational}.}
The most prominent (non-parametric) method of learning an explicit prior is arguably \gls{ml} learning of \glspl{ebm}~\cite{zach2021computed,zach2023stable,habring2025energy}. To the contrary, score matching typically yields only a model of $\nabla \Ec_\theta$\footnote{in practice, for better performance the score is typically not learned as a gradient}, and GANs~\cite{goodfellow2020generative}, VAEs~\cite{diederik2019introduction}, diffusion models~\cite{Song2021stochastic}, flow matching~\cite{lipman2023flow}, and more generally stochastic interpolants~\cite{albergo2025stochastic} provide a transformation from a latent distribution to $\mu_\theta$ which all constitute implicit priors.
The vast literature on diffusion, flow, and consistency models clearly shows that in recent years implicit prior learning has been the dominant strategy in the machine learning community. Nonetheless, we believe that explicit priors offer several key advantages:
Firstly, a model only providing samples of $\mu_\theta$\footnote{such as flow models, GANs \etc} is typically difficult to adapt for conditional sampling, that is, sampling from posterior distributions of the form
\begin{equation}
    \mu_\theta(\dd x|y) \propto p(y|x)\mu_\theta(\dd x)
\end{equation}
where $p(y|x)$ the likelihood, that is, the density of the conditional distribution of $y|x$.
Consequently, substantial research has been devoted to the non-trivial application of diffusion- or flow-models to inverse problems (\cite{hamu2024dflow,pourya2026flower,chung2023diffusion}, see~\cite{daras2024survey} for a survey in the case of diffusion models). While methods providing access to $\nabla\Ec_\theta$ but not to $\Ec_\theta$ can be combined with likelihoods for posterior sampling or optimization in a straight-forward manner, access to $\Ec_\theta$ yields additional benefits by providing a scoring mechanism and enabling the use of Metropolization to generate unbiased samples~\cite{balcerak2026energy,griesbacher2026generating}.

\paragraph{Contributions}
We provide the following contributions:
\begin{enumerate}
    \item We introduce~\gls{emma}, a new method for explicitly learning an \gls{ebm} $\Ec_\theta$ from data $(x_i)_i\sim \mu_\data$ such that the Gibbs distribution $\tfrac{1}{Z_\theta}\exp{-\Ec_\theta(x)}\approx \mu_\data(x)$.
    \item We provide a thorough theoretical analysis of the method. In particular, in addition to general well-posedness, we show that the proposed training method recovers score matching in an appropriate limit. This is the case for fully supported $\mu_\data$ as well as for $\mu_\data$ living only on a smooth submanifold of $\R^d$. In particular, our method, thus, provides a simple way to perform approximate score matching on smooth submanifolds. 
    \item In the case that $\mu_\data$ is supported on a smooth submanifold, we show how \gls{name} can be used to estimate the dimension of the submanifold.
    \item We conduct numerical experiments in various regimes ranging from low-dimensional toy examples (spiral) to computionally challenging imaging inverse problems (denoising, MRI).
\end{enumerate}

\section{Related works}
We omit a discussion of methods learning an implicit prior in the above explained sense as the literature in this context is far too rich and since our focus is on explicit priors anyway.

The standard approach in the machine learning literature for learning \glspl{ebm} in an explicit way is \gls{ml} estimation and, as a variation thereof, contrastive divergence, where the gradient estimation within~\gls{ml}, which requires computing a Monte Carlo estimate, is approximate with very few steps of a Markov chain sampler~\cite{tieleman2008training,tu2023kspace,guan2023magnetic,nijkamp2020anatomy,du2019implicit,roth2005fields,zach2021computed,zach2023stable,habring2025energy}.

In addition, there is substantial literature on learning of regularization functionals, used for variational methods for solving inverse problems,\footnote{which corresponds to maximum a-posteriori estimation in the Bayesian framework} the most prominent strategy being bilevel learning~\cite{kunisch2013bilevel,hertrich2026learning,habring2025energy}. While such bilevel approaches yield an explicit energy $\Ec_\theta$ as well, we want to highlight that, contrary to \gls{ml}, which is equivalent to minimizing $\theta\mapsto \KL(\mu_\data|\mu_\theta)$, bilevel learning is not equivalent to any divergence minimization and therefore, there is no theoretical guarantee that $\mu_\theta\approx\mu_\data$ in a meaningful way. For other approaches of learning regularizers, we refer to the survey~\cite{hertrich2026learning}.



\section{Notation and preliminaries}
We denote the Euclidean norm on $\R^d$ as $|x| = \sqrt{\sum_{i=1}^d|x_i|^2}$. We denote the space of all probability measures on $\R^d$ as $\Pc(\R^d)$. Elements thereof are denoted using Greek letters ($\mu,\nu$ etc.) and we use subscripts to indicate measures which are distributions of random variables (\eg, $\mu_X=\law(X)$). We use Roman letters to denote densities with respect to the Lebesgue measure where again subscripts may indicate if it is the density of the distribution of a random variable (\eg, $p_X$). The isotropic Gaussian density in $\R^d$ with mean zero and variance $\sigma^2$ is denoted $\gamma_\sigma$ and we write $\gamma\coloneqq \gamma_1$. We recall the definition of the Kullback-Leibler divergence as $\KL(\mu|\nu) = \int \tfrac{\dd \mu}{\dd \nu} \dd \mu$ whenever $\mu\ll\nu$ and $\KL(\mu|\nu) = \infty$ otherwise. We denote for a measure $\mu\in\R^d$ as $L^2(\mu)$ the space of functions that are square-integrable with respect to $\mu$. 

\section{EMMA: Energy matching on manifolds with ambient perturbations}
We denote the data distribution and a random variable thereof as $\mu_X$ and $X$ and $Z\sim \gamma_\sigma$. We will further denote $Y=X+Z$ and $\mu_Y = \law(Y) = \mu_X*\gamma_\sigma$.
Fix, moreover, a \emph{target profile} $\phi_\sigma\in L^2(\gamma_\sigma)$.\footnote{we will mostly restrict to $\phi_\sigma(z) = \tfrac{|z|^2}{\sigma^2}-d$} We propose the following training problem for learning $\Ec$
\begin{equation}\label{eq problem}
    \begin{aligned}
        \min_{\Ec\in L^2(\mu_Y + \mu_X)} \Lc_\sigma(\Ec)\coloneqq&\frac{1}{2}\mathbb{E}_{X\sim \mu_X,Z\sim \gamma_\sigma}\left[|\Ec(X + Z) - \Ec(X) - \phi_\sigma(Z)|^2\right] \\
        &+ \lambda\frac{1}{2}\mathbb{E}_{X\sim \mu_X}\left[|\Ec(X)|^2\right].
    \end{aligned}\tag{P}
\end{equation}
Since most of our analysis concerns the above problem as optimization over the entire space $L^2(\mu_Y + \mu_X) = L^2(\mu_X)\cap L^2(\mu_Y)$ and not merely over the parameter space of a concrete parametrization $\Ec_\theta$ via learnable parameters $\theta$, we drop the index $\theta$.

\begin{remark}
We motivate the proposed objective as follows.
\begin{enumerate}
    \item Our original motivation was the manifold hypothesis, that is, the assumption that $\mu_X$ is supported on a submanifold $\Mc$ with dimension $k<d$. Assume $\phi_\sigma$ to be a strictly convex function which admits its minimum at zero. Then, since with probability one, for $(X,Z) \sim \mu_X\otimes\gamma_\sigma$, $X+Z\notin \Mc$, the first part of the objective incentivizes $\Ec$ to increase like a strictly convex function when moving away from the data manifold.
    
    A second interpretation of the first term in~\cref{eq problem} which makes sense also when $\mu_X$ admits full support is that the first term in~\cref{eq problem} corresponds to a \emph{finite differences score matching} loss. Indeed, if we assume for simplicity for now that $\phi_\sigma(z) = |z|^2$, by the mean value theorem, we find for some $\xi\in [0,1]$
    \begin{equation}
        \begin{aligned}
            \Ec(X + Z) - \Ec(X) - \phi_\sigma(Z)
            = \inner{\nabla \Ec(X+\xi Z) - Z}{Z}.
        \end{aligned}
    \end{equation}
    meaning that~\cref{eq problem} enforces $\nabla \Ec(X+\xi Z) \approx Z$ loosely resembling Tweedie's identity as in denoising score matching.
    We will later show that the proposed model, indeed, recovers score matching as $\sigma\to 0$.

    \item The second term in~\cref{eq problem} has two purposes. From a modeling perspective, it ensures that for $X\sim \mu_X$, $\Ec(X)$ is small on average. From a mathematical perspective, it also acts as a regularization of the training problem, rendering it well-posed for any $\lambda>0$. 

    \item The parameter $\sigma>0$ is the standard deviation of the noise perturbation. In particular, under the manifold hypothesis, $\sigma$ controls how much of the ambient space is explored during training.
    As mentioned above, for $\sigma\to 0$ we recover score matching indicating that the learning becomes more accurate as $\sigma\to 0$. However, due to the concentration on $\Mc$, too small choices for $\sigma$ may prohibit the learning of a meaningful extension of $\Ec$ to the ambient space $\R^d$ leading to potential failure of gradient based sampling using $\Ec$. Moreover, training may become numerically unstable for small $\sigma$.
\end{enumerate}
\end{remark}

\subsection{Well-posedness and optimality conditions}
We begin with the following fundamental well-posedness result whose proof can be found in~\cref{proof:well-posedness}.
\begin{proposition}[Well-posedness]\label{prop:well-posedness}
    Assume $\phi_\sigma\in L^2(\gamma_\sigma)$. Then, the objective $\Lc_\sigma$ admits a unique solution $\Ec_\sigma\in L^2(\mu_Y + \mu_X)$. Moreover, denoting
    \begin{equation}\label{eq:operators_OC1}
        \begin{aligned}
            A\Ec(y) &\coloneqq \E\left[\Ec(X) + \phi_\sigma(Z)\;\middle|\; Y=y\right],\quad 
            P\Ec(x) \coloneqq \mathbb{E}\left[ \Ec(Y) - \phi_\sigma(Z)\;\middle|\;X=x\right],
        \end{aligned}
    \end{equation}
    the solution $\Ec_\sigma$ is uniquely characterized by the optimality condition
    \begin{equation}\label{eq:OC1}
        \begin{aligned}
            (\Ec_\sigma - A{\Ec_\sigma}) \mu_Y
            + ((1+\lambda) \Ec_\sigma - P\Ec_\sigma) \mu_X=0.
        \end{aligned}
    \end{equation}
\end{proposition}
Note that the above optimality conditions, specifically the operator $P$ simplify under the assumption that $\E[\phi_\sigma(Z)] = \E[\phi_\sigma(Z)|X=x]=0$ where the first equality is due to $X\perp Z$. Motivated by this observation, we impose the following assumptions on $\phi_\sigma$ which include additionally some other properties which will be crucial in the forthcoming analysis. \Cref{ass:phi} will be assumed from now on for all following results.
\begin{assumption}[Target profile $\phi_\sigma$]\label{ass:phi}
    The family $(\phi_\sigma)_\sigma$ satisfies $\phi_\sigma(z) = \phi(\tfrac{z}{\sigma})$ for some $\phi\in L^2(\gamma)$ which is even, that is, $\phi(u)=\phi(-u)$ and grows at most polynomially and for $U\sim \gamma$ it holds
    \begin{equation}
        \E[\phi(U)]=0,\quad \E[\phi(U) UU^\top] = 2\id.
    \end{equation}
\end{assumption}
\begin{example}
    A concrete example which we will consider primarily is $\phi(u) = \abs{u}^2 - d$.
\end{example}
An additional simplification of the optimality conditions~\cref{eq:OC1} follows when $\mu_Y\perp\mu_X$. Note that this is in particular the case whenever $\mu_X$ is supported on a $k$-dimensional submanifold $\Mc$ of $\R^d$ with $k<d$ as in this case $\Mc$ is a Lebesgue null-set in $\R^d$ whereas $\mu_Y$ is absolutely continuous with respect to the Lebesgue measure in $\R^d$.
\begin{corollary}\label{cor:singular_measures}
    Assume that $\mu_Y\perp \mu_X$. Then $\Ec_\sigma$ solves~\eqref{eq problem} if and only if 
    \begin{equation}\label{eq:singular_measures_oc}
        \begin{cases}
            \Ec_\sigma(y) = \E\left[\Ec_\sigma(X) + \phi_\sigma(Z)\;\middle|\; Y=y\right]\quad &\text{$\mu_Y$-a.e. $y$}\\
            \Ec_\sigma(x) = (1+\lambda)^{-1}\mathbb{E}\left[ \Ec_\sigma(x+Z)\right]\quad &\text{$\mu_X$-a.e. $x$}.
        \end{cases}
    \end{equation}
\end{corollary}
\begin{proof}
    If $\mu_X\perp\mu_Y$, both summands in~\cref{eq:OC1} have to be zero.
\end{proof}
Crucially, we emphasize that $\Ec_\sigma$ is defined differently on the supports of $\mu_X$ and $\mu_Y$. In particular, in general the first condition of $\Ec_\sigma$ in~\cref{eq:singular_measures_oc} evaluated at a point $x\in \Mc$ will contradict the second condition. That is, for the solution $\Ec_\sigma$ in general we have for $x\in \Mc$
\begin{equation}
    \begin{aligned}
        \E\left[\Ec_\sigma(X) + \phi_\sigma(Z)\;\middle|\; Y=x\right] \neq (1+\lambda)^{-1}\mathbb{E}\left[ \Ec_\sigma(x+Z)\right].
    \end{aligned}
\end{equation}
In order to avoid confusion, we will therefore introduce distinct notations for $\Ec_\sigma$ as a function in $L^2(\mu_X)$ versus a function in $L^2(\mu_Y)$. Specifically, we denote $\Ec_\sigma = a_\sigma$ $\mu_X$-a.e. and $\Ec_\sigma = F_\sigma$ $\mu_Y$-a.e. so that~\cref{eq:singular_measures_oc} reads as
\begin{equation}\label{eq:singular_measures_oc2}
    \begin{cases}
        F_\sigma(y) = \E\left[a_\sigma(X) + \phi_\sigma(Z)\;\middle|\; Y=y\right]\quad &\text{$\mu_Y$-a.e. $y$}\\
        a_\sigma(x) = (1+\lambda)^{-1}\mathbb{E}\left[ F_\sigma(x+Z)\right]\quad &\text{$\mu_X$-a.e. $x$}.
    \end{cases}
\end{equation}
In the empirical data setting we obtain the following result proven in~\cref{proof:empirical_data}.
\begin{corollary}[Explicit solution for empirical data]\label{prop:empirical_data}
    Assume $\mu_X = \tfrac{1}{N}\sum_{i=1}^N\delta_{x_i}$. Denote $w_i(y) = \frac{\gamma_\sigma(y-x_i)}{\sum_j \gamma_\sigma(y-x_j)}$
    and
    \begin{equation}
        M_{i,j} \coloneqq \mathbb{E}\left[ w_j(x_i+Z)\right],\quad b_i \coloneq \sum_{j}\mathbb{E}\left[ \phi_\sigma(x_i+Z-x_j)w_j(x_i+Z)\right].
    \end{equation}
    Then with $a_\sigma = (a_\sigma(x_i))_i$ we have
    \begin{equation}\label{eq:linear_system}
        ((1+\lambda)\id - M)a_\sigma = b
    \end{equation}
    and
    \begin{equation}\label{eq:Ey_explicit}
        F_\sigma(y) = \sum_{i} (a_\sigma(x_i)+ \phi_\sigma(y-x_i))w_i(y).
    \end{equation}
    \Cref{eq:linear_system} admits a unique solution for every $\lambda>0$
    and a solution that is unique modulo constant shifts for $\lambda=0$.
\end{corollary}

\subsection{Small perturbation limit and relation to score matching}
We have mentioned above that the proposed learning problem~\cref{eq problem} may be viewed as a finite differences approximation of score matching. In the following we will make this precise and show that the solutions $(\Ec_\sigma)_\sigma$ do, in fact, converge to the minimizer of score matching and therefore also to the ground truth energy $-\log \frac{\dd \mu_X}{\dd x}$.
To do so we consider two settings: First we show the result in the case that $\mu_X$ is fully supported and admits a strictly positive density on $\R^d$. Afterward we consider the case of the data distribution being supported on a submanifold of $\R^d$.
\subsubsection{Fully supported $\mu_X$}
Before considering convergence of solutions, we derive an expansion of the loss with respect to $\sigma$ (see~\cref{proof:SM_loss} for a proof).
\begin{proposition}\label{prop:SM_loss}
    Define the score matching loss $\Lc_{\SM,\Delta}(\Ec) = \E[\tfrac{1}{2}|\nabla\Ec(X)|^2 - \Delta\Ec(X)]$.
    Let $\Ec\in C^4(R^d)$ such that there exist $\alpha,m>0$ such that
    \begin{equation}\label{eq:derivative_bound}
        \|D^k\Ec(x)\|\leq \alpha(1+|x|^{m}),\quad \text{$x\in \R^d$, $k=0,1,\dots 4$}
    \end{equation}
    and $\int |x|^{2m}\dd \mu_X(x)<\infty$.
    Then,
    \begin{equation}
        \frac{\Lc_\sigma(\Ec) - \frac{1}{2}\E[|\phi(U)|^2]}{\sigma^2} = \Lc_{\SM,\Delta}(\Ec) + \frac{\lambda}{2\sigma^2}\E[|\Ec(X)|^2] + \Oc(\sigma^2).
    \end{equation}
    where the $\Oc(\sigma^2)$ term depends on $\alpha$ and $m$.
\end{proposition}
\begin{remark}
    If $\mu_X(\dd x) = p_X(x)\dd x$ with $p_X$ sufficiently regular, integration by parts yields
    \begin{equation}
        \begin{aligned}
            \Lc_{\SM,\Delta}(\Ec)
            =& \E[\tfrac{1}{2}|\nabla\Ec(X)|^2 + \nabla\Ec(X)\cdot\nabla\log p_X(X)]\\
            =& \E[\tfrac{1}{2}|\nabla\Ec(X) + \nabla\log p_X(X)|^2] + \text{const.}
        \end{aligned}
    \end{equation}
    where the latter is also well-defined for only once (weakly) differentiable $\Ec$ at the cost of requiring $\log p_X$ to be (weakly) differentiable.
\end{remark}
Formally,~\cref{prop:SM_loss} already suggests the convergence of the the minimizers $\Ec_\sigma$ of $\Lc_\sigma$ to a minimizer of $\Lc_{\SM,\Delta}$ if $\lambda/\sigma^2\to 0$ as $\sigma\to 0$.
Of course, several technical details have to be taken care of to prove this convergence rigorously. 
The proof of the following result can be found in~\cref{proof:gamma_conv}.
\begin{theorem}\label{thm:gamma_conv}
    Assume $\mu_X(\dd x) = p_X(x)\dd x$ and $p_X\in C^2(\R^d)$ is strictly positive, bounded, $L$-smooth,\footnote{\ie, $\nabla\log p_X$ is $L$-Lipschitz} and admits Gaussian tails, \ie, there exists $\epsilon>0$ such that $\int \exp{\epsilon |x|^2}\dd \mu_X(x)<\infty$.
    Denote $\Lc_{\SM}(\Ec) = \E[\tfrac{1}{2}|\nabla\Ec(X)|^2 + \nabla\Ec(X)\cdot\nabla\log p_X(X)]$.
    Then we have the following:
    \begin{enumerate}
        \item Let $\lambda=\lambda_\sigma = \lambda_0 \sigma^2$ for some $\lambda_0>0$ and let $\hat \Ec_\SM$ be the unique solution of
        \begin{equation}
            \min_{\Ec} \Lc_{\SM}(\Ec) + \frac{\lambda_0}{2}\E[|\Ec(X)|^2].
        \end{equation}
        Then it holds true that $\Ec_\sigma\rightharpoonup \hat \Ec_\SM$ in $L^2(\mu_X)$ and 
        \begin{equation}
            \lim_{\sigma\to 0}\frac{\Lc_\sigma(\Ec_\sigma) - \frac{1}{2}\E[|\phi(U)|^2]}{\sigma^2} = \min_{\Ec} \Lc_{\SM}(\Ec) + \frac{\lambda_0}{2}\E[|\Ec(X)|^2].
        \end{equation}
        \item Let $\lambda=\lambda_\sigma>0$, $\tfrac{\lambda_\sigma}{\sigma^2}\to 0$ as $\sigma \to 0$. Moreover, assume $\mu_X$ satisfies a Poincar\'e inequality, that is, there exists $C_P>0$ such that for any locally Lipschitz $f$ it holds
        \begin{equation}
            \int (f-\bar f)^2\dd \mu_X \leq C_P \int |\nabla f|^2 \dd \mu_X.
        \end{equation}
        Set $\hat \Ec_\SM(x) = -\log p_X(x) + \int \log p_X \dd \mu_X$ the centered ground truth potential. Then $\Ec_\sigma\rightharpoonup \hat \Ec_\SM$ in $L^2(\mu_X)$ and it holds
        \begin{equation}
            \lim_{\sigma\to 0}\frac{\Lc_\sigma(\Ec_\sigma) - \frac{1}{2}\E[|\phi(U)|^2]}{\sigma^2} = \min_{\Ec} \Lc_{\SM}(\Ec).
        \end{equation}
    \end{enumerate}
\end{theorem}
\subsubsection{Data supported on a submanifold}
In machine learning it is common to be confronted with $d$-dimensional data that \emph{lives} on a lower dimensional submanifold of $\R^d$~\cite{farghly2026diffusion,loaiza2024deep}. In this case,~\cref{thm:gamma_conv} is not applicable as the proof heavily made use of the fact that $\mu_X$ admits a sufficiently regular Lebesgue density on $\R^d$. In the following we, thus, adapt the result to the manifold setting. We make the following assumption which is commonly used in the literature~\cite{farghly2026diffusion,loaiza2024deep}.
\begin{assumption}[Manifold hypothesis]\label{ass:manifold}
    The data distribution $\mu_X$ is supported on a compact, connected, and smooth $k$-dimensional submanifold $\Mc$ of $\R^d$ without boundary and $k<d$. Moreover, $\mu_X(\dd x) = p_X(x) \vol_\Mc(\dd x)$ where $\vol_\Mc$ is the canonical volume measure on $\Mc$ and the density $p_X$ is strictly positive and smooth.
\end{assumption}
Since $k<d$ it holds $\mu_Y\perp \mu_X$ and~\cref{cor:singular_measures} applies. Therefore, $\Ec_\sigma$ is characterized by the linear system
\begin{equation}\label{eq:OC_manifold_main}
    \begin{cases}
        F_\sigma(y) = \E[a_\sigma(X) + \phi_\sigma(y-X)\;|\; Y=y]\quad &\text{$\mu_Y$-a.e. $y$}\\
        a_\sigma(x) = (1+\lambda)^{-1}\E[F_\sigma(x+Z)]\quad &\text{$\mu_X$-a.e. $x$}
    \end{cases}
\end{equation}
where we recall that $a_\sigma = \Ec_\sigma|_{\Mc}$ $\mu_X$-a.e. and $F_\sigma = \Ec_\sigma$ $\mu_Y$-a.e. We obtain the following manifold-analog of~\cref{thm:gamma_conv}. For a proof see~\cref{appendix_manifold} and, in particular, \cref{proof:manifold}.
\begin{theorem}\label{thm:manifold}
    Fix $\phi(u) = |u|^2-d$ and let $\lambda=\lambda_\sigma>0$ such that $\tfrac{\lambda_\sigma}{\sigma^2}\to 0$ as $\sigma\to 0$. Denote the centered ground truth energy as
    \begin{equation}
        a_*(x) \coloneq -\log p_X(x) + \int \log p_X(x)\dd \mu_X(x)
    \end{equation}
    Then we have
    \begin{equation}
        \|a_\sigma - a_*\|_{L^2(\mu_X)}\to 0,\quad \text{and}\quad 
        \|F_\sigma|_\Mc + (d-k) - a_*\|_{L^2(\mu_X)}\to 0.
    \end{equation}
\end{theorem}
\begin{remark}
    Some comments are in order:
    \begin{enumerate}
        \item Note that both convergences are only on $\Mc$. This is a consequence of the fact that $\mu_Y$ concentrates on $\Mc$ as $\sigma\to 0$. 
        \item In fact the notation $F_\sigma|_\Mc$ is ambiguous as $F_\sigma$ is technically only defined $\mu_Y$-a.e. What we mean is simply the representation of $F_\sigma$ in~\cref{eq:OC_manifold_main} evaluated on $\Mc$.
        \item The above result yields a method for estimating the intrinsic dimension of $\Mc$. Indeed, we expect for $\mu_X$-a.e. $x$ and small $\sigma$ that $k = F_\sigma(x) - a_\sigma(x) + d$.
    \end{enumerate}
\end{remark}

\section{Practical implementation and numerical experiments}
In this section show numerical results in small-scale toy examples as well as in high-dimensional inverse imaging problems.

\subsection{A Simple 2D toy example}
To demonstrate some key features of our method, we first investigate an illustrative 2D toy example. Let \( \Mc \) be a one-dimensional spiral of length \( L \) defined by 
\begin{equation}
    \begin{pmatrix}
        r(\theta)\cos\theta\\r(\theta)\sin\theta
    \end{pmatrix}, \qquad r(\theta) = 0.3 + 0.1\theta, \qquad 0 \leq \theta \leq 4\pi.
\end{equation}
Let $s$ be the parameter for an arc-length parametrization of $\Mc$, then we define the ground truth energy on $\Mc$ as
\begin{equation}
    a_\star (s) = 2\cdot\left( \frac{2s}{L-1} \right)^2, \qquad 0 \leq s \leq L.
\end{equation}
We subsequently build a dataset of \num{6400} points by rejection sampling from \( p(s) \propto e^{-E_\star (s)} \). 
Then we solve for the exact solution $a_\sigma$.
In addition we train a small \gls{mlp}, which parameterizes \( F_\sigma \), using \cref{eq problem}---recall that the the corresponding energy on \( \Mc \) (\ie \( a_\sigma \)) can be computed via \( a_\sigma(x) = (1+\lambda)^{-1}\mathbb{E}\left[ F_\sigma(x+Z)\right] \) \cref{eq:singular_measures_oc2}.

To demonstrate the benefit of an explicit prior with access to the energy, not merely its gradient, we sample from the learned energy using both the \gls{ula}---which only needs access to the gradient---and the \gls{mala}---which additionally requires evaluation of the target density up to normalization. Using these samples, we compute the \gls{kde}, which we can compare to the ground truth \( e^{-E_\star} \) and \( F_\sigma \) in the normal direction.

\begin{figure}
    \centering
    \includegraphics[width=\linewidth]{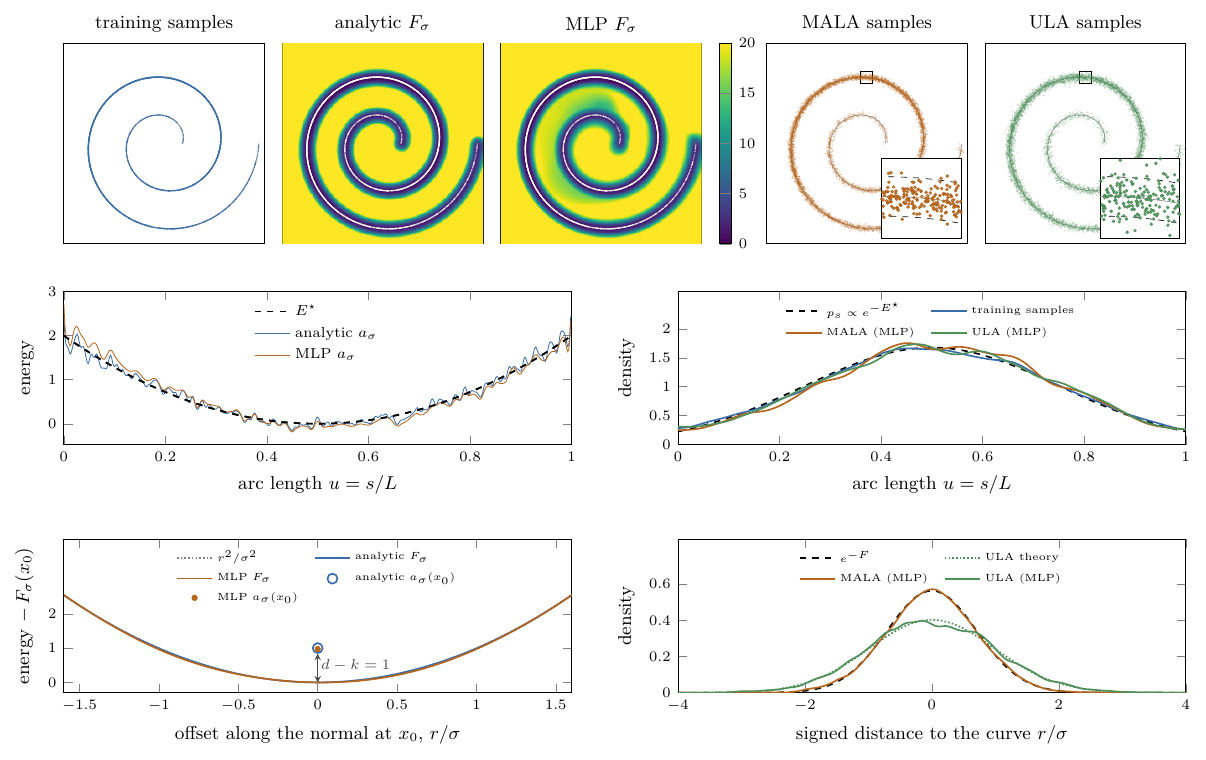}
    \caption{Top: Training samples on \( \Mc \), the analytic and learned \( F_\sigma \) and samples from \glsxtrshort{mala} and \glsxtrshort{ula} (the dashed lines in the zoom show the \( 2\cdot \std \) band of \( e^{-F_\sigma} \). Middle: Both the analytic solution and the \glsxtrshort{mlp} recover the energy on the spiral; the \glsxtrshortpl{kde} over samples recover the density along the spiral. Bottom: The gap between the ambient energy \( F_\sigma \) and the on-manifold energy \( a_\sigma \) is approximately \( d-k = 1 \); the \gls{kde} of the \glsxtrshort{mala} recovers \( e^{-F_\sigma} \), that of \glsxtrshort{ula} the expected \emph{larger} variance.}
    \label{fig:toy}
\end{figure}

The results can be found in~\Cref{fig:toy}. In the neighborhood of the spiral, \( p(r) \propto e^{-\frac{r^2}{\sigma^2}} \) (\ie a Gaussian with variance \( \sigma^2 / 2 \)). Along $\Mc$ both methods recover the target. However, in directions orthogonal to the spiral, \gls{ula} substantially overestimates the variance whereas \gls{mala} yields unbiased samples as expected. 

\subsection{Preliminary results for denoising and undersampled \gls{mri} reconstruction}
\begin{figure}
    \centering
    \begin{tikzpicture}[font=\footnotesize]
      \def\w{2.6}    
      \def\h{1.7351}    
      \def\g{0.12}   
      \def\m{0.12}   
      \def\b{0.4}    
      \def\z{0.954}   
      \pgfmathsetmacro{\hb}{0.8 * \h}           
      \pgfmathsetmacro{\B}{2 * \h + \m + \b}    
      \newcommand{\zoomed}[3][0]{%
        \begin{scope}[shift={({(#2) * (\w + \g)}, {#1})}]
          \node[anchor=south west, inner sep=0] at (0, 0) {\includegraphics[width=\w cm]{figures/bsds/#3}};
          \draw[yellow, semithick] ({291 / 481 * \w}, {87 / 321 * \h}) rectangle ({379 / 481 * \w}, {175 / 321 * \h});
          \node[anchor=south west, inner sep=0, draw=yellow, semithick] at (0, 0)
            {\includegraphics[width=\z cm, viewport=291 87 379 175, clip]{figures/bsds/#3}};
        \end{scope}}
      \newcommand{\recon}[4]{%
        \zoomed[-(#2) * \B]{#1}{#3.png}
        \node[anchor=north west, inner sep=1.5pt, text=white, fill=black, fill opacity=0.5, text opacity=1, font=\scriptsize]
          at ({(#1) * (\w + \g)}, {-(#2) * \B + \h}) {#4};
        \zoomed[-(#2) * \B - \m - \h]{#1}{#3_diff.png}}
      \newcommand{\gt}[3]{%
        \zoomed[-(#2) * \B]{#1}{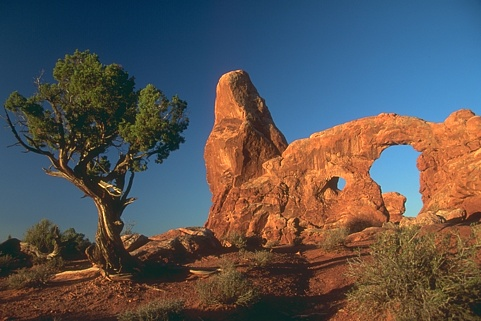}
        \node[anchor=north west, inner sep=0, draw] (bar) at ({(#1) * (\w + \g) + 0.05}, {-(#2) * \B - \m - (\h - \hb) / 2})
          {\includegraphics[width=0.22cm, height=\hb cm]{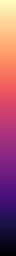}};
        \node[anchor=west, inner sep=1pt] at (bar.north east) {#3};
        \node[anchor=west, inner sep=1pt] at (bar.south east) {0};
        \node[anchor=north, rotate=90, inner sep=2pt] at ([xshift=0.12cm] bar.east) {\(|x - x_{\mathrm{gt}}|\)};}
    
      \foreach \c/\t in {0/{Noisy}, 1/{TV}, 2/{CBM3D}, 3/{Ours}, 4/{Ground truth}}
        \node[anchor=south] at ({\c * (\w + \g) + \w / 2}, \h + 0.05) {\t};
      \foreach \r/\t in {0/{\(\sigma = 15/255\)}, 1/{\(\sigma = 25/255\)}, 2/{\(\sigma = 50/255\)}}
        \node[rotate=90, anchor=south] at (-0.05, {-\r * \B - \m / 2}) {\t};
    
      \recon{0}{0}{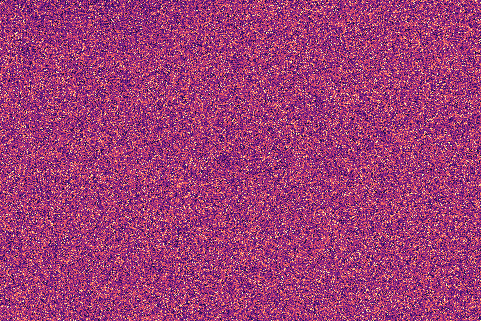}{24.71}
      \recon{1}{0}{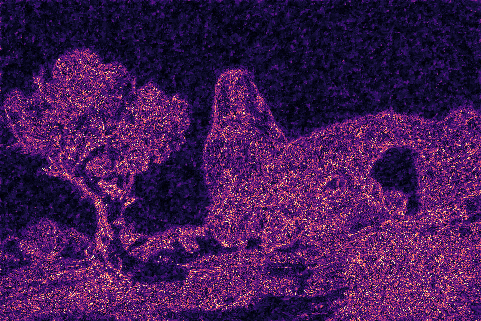}{30.16 / 0.852}
      \recon{2}{0}{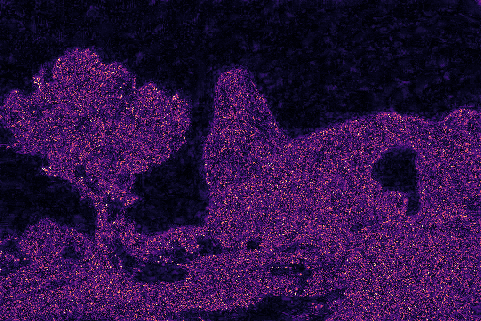}{32.73 / \textbf{0.932}}
      \recon{3}{0}{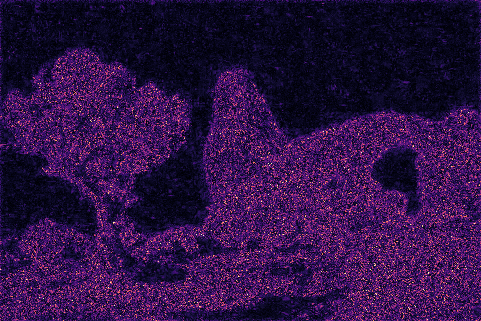}{\textbf{32.88} / 0.932}
      \gt{4}{0}{0.1}
      \recon{0}{1}{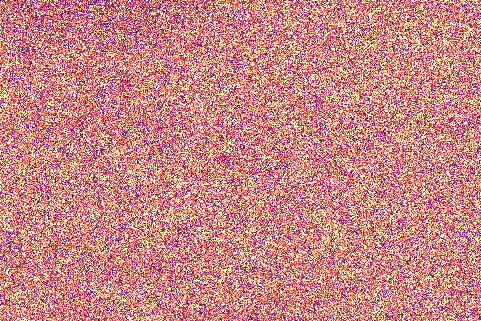}{20.44}
      \recon{1}{1}{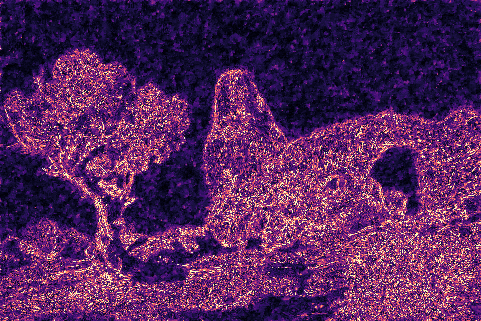}{27.84 / 0.770}
      \recon{2}{1}{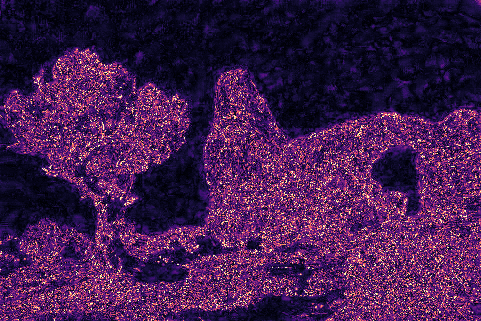}{29.72 / 0.865}
      \recon{3}{1}{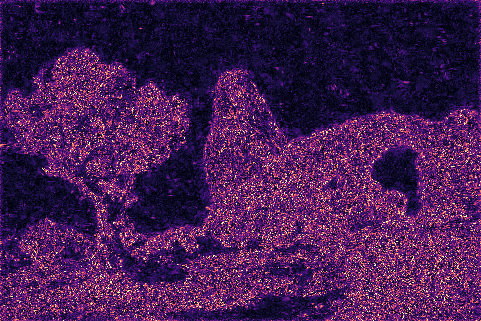}{\textbf{29.86} / \textbf{0.870}}
      \gt{4}{1}{0.1}
      \recon{0}{2}{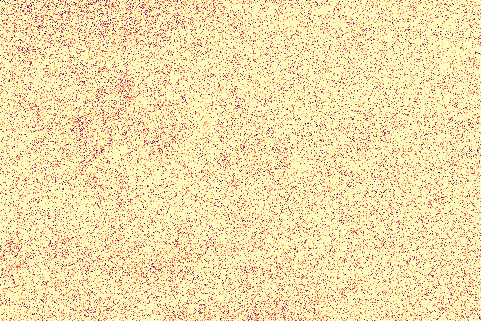}{14.99}
      \recon{1}{2}{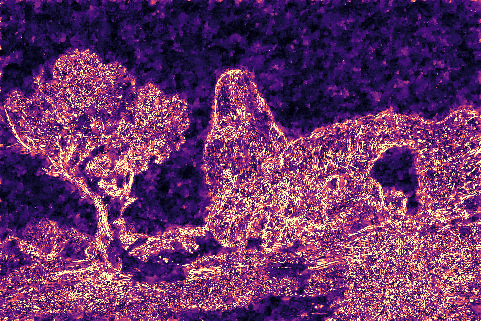}{25.49 / 0.650}
      \recon{2}{2}{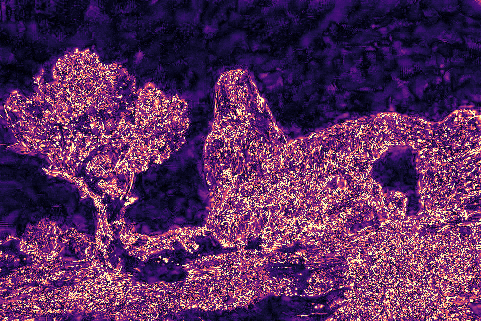}{\textbf{26.51} / \textbf{0.730}}
      \recon{3}{2}{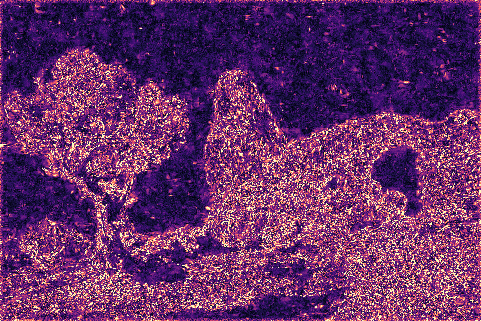}{26.38 / 0.715}
      \gt{4}{2}{0.1}
    \end{tikzpicture}
    \caption{Denoising results for three different noise levels \( \sigma \in \{ 15/255, 25/255, 50/200 \} \) and a the corresponding difference images. The insets show PSNR/ SSIM of the respective image.}
    \label{fig:denoising}
\end{figure}

\begin{figure}
    \centering
    \begin{tikzpicture}[font=\footnotesize]
      \def\w{2.6}    
      \def\g{0.12}   
      \def\m{0.12}   
      \def\b{0.4}    
      \def\z{1.05}   
      \def\k{0.85}   
      \pgfmathsetmacro{\hb}{0.8 * \w}           
      \pgfmathsetmacro{\B}{2 * \w + \m + \b}    
      \newcommand{\zoomed}[4]{%
        \begin{scope}[shift={({(#1) * (\w + \g)}, {-(#2) * \B})}]
          \node[anchor=south west, inner sep=0] at (0, 0) {\includegraphics[width=\w cm]{figures/mri/#3}};
          \draw[yellow, semithick] ({70 / 320 * \w}, {140 / 320 * \w}) rectangle ({150 / 320 * \w}, {220 / 320 * \w});
          \node[anchor=south east, inner sep=0, draw=yellow, semithick] at (\w, 0)
            {\includegraphics[width=\z cm, viewport=70 140 150 220, clip]{figures/mri/#3}};
          #4
        \end{scope}}
      \newcommand{\recon}[5][]{%
        \zoomed{#2}{#3}{#4.png}{#1}
        \node[anchor=north west, inner sep=1.5pt, text=white, fill=black, fill opacity=0.5, text opacity=1, font=\scriptsize]
          at ({(#2) * (\w + \g)}, {-(#3) * \B + \w}) {#5};
        \node[anchor=north west, inner sep=0] at ({(#2) * (\w + \g)}, {-(#3) * \B - \m}) {\includegraphics[width=\w cm]{figures/mri/#4_diff.png}};}
      \newcommand{\maskinset}[1]{\node[anchor=north east, inner sep=0, draw=white, semithick] at (\w, \w)
        {\includegraphics[width=\k cm]{figures/mri/#1}};}
      \newcommand{\gt}[1]{%
        \zoomed{4}{#1}{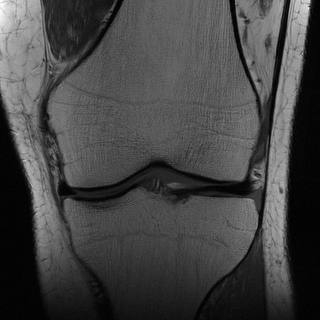}{}
        \node[anchor=north west, inner sep=0, draw] (bar) at ({4 * (\w + \g) + 0.05}, {-(#1) * \B - \m - (\w - \hb) / 2})
          {\includegraphics[width=0.22cm, height=\hb cm]{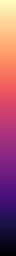}};
        \node[anchor=west, inner sep=1pt] at (bar.north east) {0.2};
        \node[anchor=west, inner sep=1pt] at (bar.south east) {0};
        \node[anchor=north, rotate=90, inner sep=2pt] at ([xshift=0.12cm] bar.east) {\(|x - x_{\mathrm{gt}}|\)};}
    
      \foreach \c/\t in {0/Zero-filled, 1/TV, 2/U-Net, 3/Ours, 4/Ground truth}
        \node[anchor=south] at ({\c * (\w + \g) + \w / 2}, \w + 0.05) {\t};
      \foreach \r/\t in {0/1D Gaussian \(8\times\), 1/2D Gaussian \(8\times\), 2/{Radial, 33 spokes}}
        \node[rotate=90, anchor=south] at (-0.05, {-\r * \B - \m / 2}) {\t};
    
      \recon[\maskinset{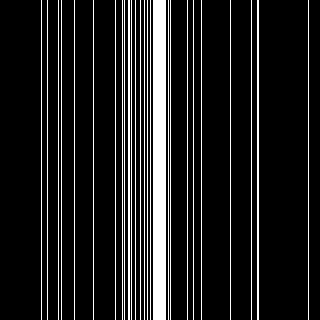}]{0}{0}{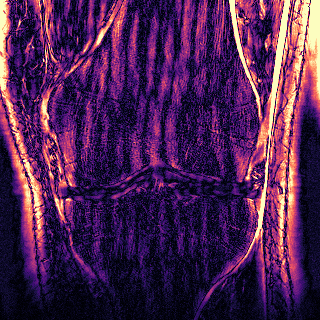}{22.22 / 0.597}
      \recon{1}{0}{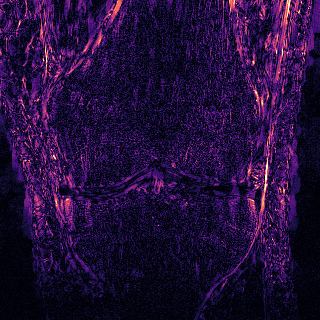}{28.94 / 0.742}
      \recon{2}{0}{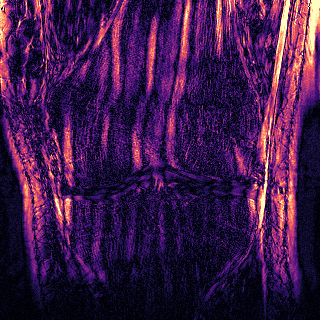}{24.69 / 0.693}
      \recon{3}{0}{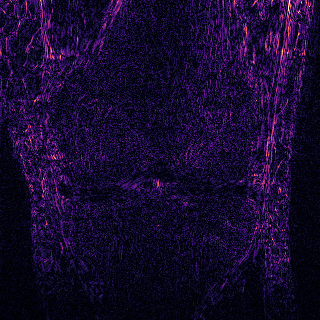}{\textbf{31.79 / 0.821}}
      \gt{0}
      \recon[\maskinset{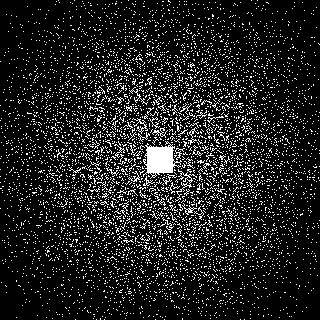}]{0}{1}{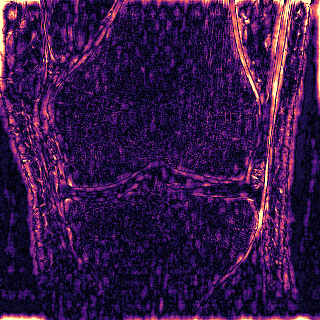}{25.52 / 0.622}
      \recon{1}{1}{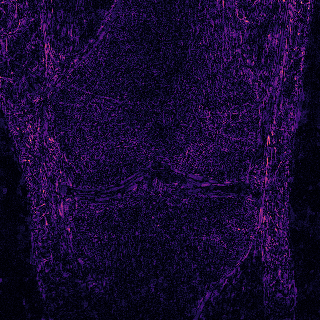}{32.15 / 0.802}
      \recon{2}{1}{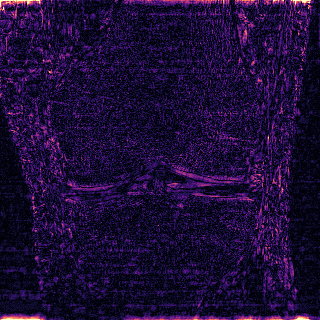}{30.21 / 0.776}
      \recon{3}{1}{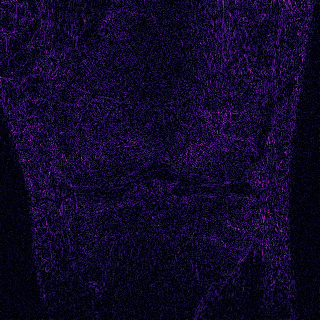}{\textbf{34.22 / 0.856}}
      \gt{1}
      \recon[\maskinset{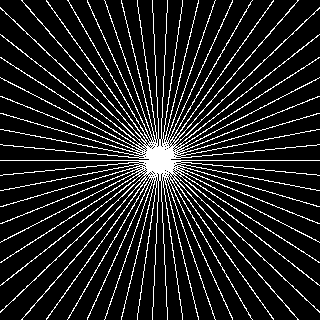}]{0}{2}{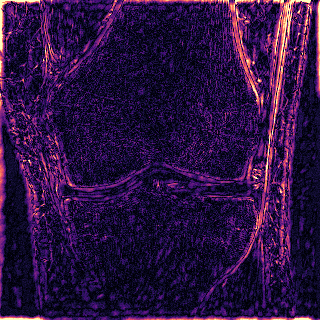}{26.74 / 0.682}
      \recon{1}{2}{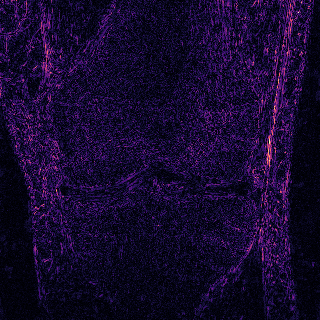}{32.15 / 0.810}
      \recon{2}{2}{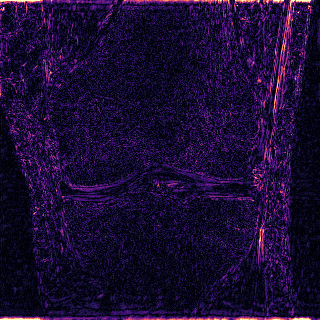}{30.19 / 0.791}
      \recon{3}{2}{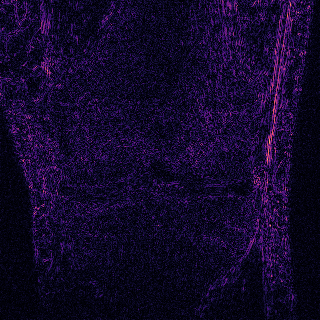}{\textbf{33.13 / 0.843}}
      \gt{2}
    \end{tikzpicture}
    \caption{MRI reconstruction results and difference images on three representative undersampling masks (shown as insets on the zero-filled erconstruction), the PSNR / SSIM values correspond to that image.}
    \label{fig:mri}
\end{figure}

We also evaluate the proposed method on large scale imaging problems. 
To apply the method to high-dimensional image data we learn a patch-based version thereof.
In~\cref{tab:set68 results} and~\cref{fig:denoising} we show quantitative and qualitative results for denoising compared against total variation denoising and BM3D~\cite{dabov2008image} and in~\cref{tab:MRI results 128} and~\cref{fig:mri} for undersampled \gls{mri} using several different undersampling methods against total variation regularization and a U-net~\cite{ronneberger_u-net_2015,Zbontar2018FastMRI:MRI} baseline trained to map the zero-filling solution the final reconstruction. Training and evaluation for \gls{mri} reconstruction is performed on the coronal proton-density weighted fastMRI knee dataset \cite{Zbontar2018FastMRI:MRI}. For training, we extract the center \qty{50}{\percent} of slices, yielding \num{8627} training images.

\begin{table}
    \caption{Denoising results on the BSDS500 Set68: the mean PSNR and SSIM and the standard deviations. Our method performs much better than TV and comes close to BM3D.}
    \label{tab:set68 results}
    \centering
    \sisetup{separate-uncertainty, detect-weight, mode=text}
    \begin{tabular}{ll*{4}{S[table-format=2.3(3), table-align-uncertainty=false]}}
    \toprule
    {Noise} & {Metric} & {Noisy} & {TV} & {CBM3D} & {Ours} \\
    \midrule
    \multirow{2}{*}{\(\sigma = 15/255\)} & PSNR & 24.83(29) & 30.61(202) & \bfseries 33.60(199) & 33.43(176) \\
     & SSIM & 0.590(124) & 0.859(33) & \bfseries 0.926(26) & 0.924(21) \\
    \addlinespace
    \multirow{2}{*}{\(\sigma = 25/255\)} & PSNR & 20.53(36) & 28.21(227) & \bfseries 30.84(221) & 30.46(186) \\
     & SSIM & 0.416(130) & 0.786(47) & \bfseries 0.873(48) & 0.865(33) \\
    \addlinespace
    \multirow{2}{*}{\(\sigma = 50/255\)} & PSNR & 15.00(40) & 25.50(246) & \bfseries 27.52(241) & 26.74(187) \\
     & SSIM & 0.218(96) & 0.669(69) & \bfseries 0.769(70) & 0.731(49) \\
    \bottomrule
  \end{tabular}
\end{table}

\begin{table}
    \caption{Undersampled \glsxtrshort{mri} reconstruction results: mean PSNR and SSIM values, as well as the standard deviation. Our method consistently outperforms TV and U-Net, even on the mask that it was trained on.}
    \label{tab:MRI results 128}
    \centering
    \small
    \sisetup{separate-uncertainty, detect-weight, mode=text}
    \begin{tabular}{ll*{4}{S[table-format=2.3(3), table-align-uncertainty=false]}}
    \toprule
    {Mask} & {Metric} & {Zero-filled} & {TV} & {U-Net} & {Ours} \\
    \midrule
    \multirow{2}{*}{1D Gaussian \(4\times\)} & PSNR & 27.56(169) & 34.03(210) & 35.21(201) & \bfseries 36.09(236) \\
     & SSIM & 0.721(45) & 0.867(34) & 0.896(28) & \bfseries 0.904(32) \\
    \addlinespace
    \multirow{2}{*}{1D Gaussian \(8\times\)} & PSNR & 23.57(152) & 29.08(196) & 26.13(165) & \bfseries 32.32(212) \\
     & SSIM & 0.604(51) & 0.751(48) & 0.711(40) & \bfseries 0.832(41) \\
    \addlinespace
    \multirow{2}{*}{2D Gaussian \(4\times\)} & PSNR & 29.11(165) & 36.39(210) & 34.54(167) & \bfseries 38.04(205) \\
     & SSIM & 0.740(45) & 0.904(28) & 0.880(27) & \bfseries 0.929(22) \\
    \addlinespace
    \multirow{2}{*}{2D Gaussian \(8\times\)} & PSNR & 26.75(166) & 32.92(206) & 31.88(170) & \bfseries 34.88(195) \\
     & SSIM & 0.654(55) & 0.823(43) & 0.817(38) & \bfseries 0.868(33) \\
    \addlinespace
    \multirow{2}{*}{Radial, 33 spokes} & PSNR & 28.24(173) & 32.79(213) & 31.86(186) & \bfseries 33.92(215) \\
     & SSIM & 0.710(52) & 0.830(43) & 0.818(40) & \bfseries 0.856(38) \\
    \addlinespace
    \multirow{2}{*}{Radial, 22 spokes} & PSNR & 26.01(160) & 30.60(223) & 29.14(175) & \bfseries 32.11(222) \\
     & SSIM & 0.641(59) & 0.778(52) & 0.744(48) & \bfseries 0.817(45) \\
    \bottomrule
  \end{tabular}
\end{table}

\section*{Acknowledgments}
This research was funded in whole or in part by the Austrian Science Fund (FWF) \href{https://dx.doi.org/10.55776/F100800}{10.55776/F100800}, \href{https://www.fwf.ac.at/en/research-radar/10.55776/PAT4839425}{10.55776/PAT4839425}.

\bibliographystyle{plainnat}
\bibliography{references}

\appendix

\section{Postponed proofs}

\subsection{Proof of~\cref{prop:well-posedness}}\label{proof:well-posedness}
\begin{proof}
    One can easily verify that the first and second directional/G\^ateaux derivatives of $\Lc_\sigma$ in the direction(s) $\psi_1,\psi_2$ are
    \begin{equation}
        \begin{aligned}
            \Lc_\sigma'(\Ec; \psi_1) =& \mathbb{E}\left[(\Ec(X + Z) - \Ec(X) - \phi_\sigma(Z))(\psi_1(X+Z) - \psi_1(X))\right] \\
            &+ \lambda\mathbb{E}\left[\Ec(X)\psi_1(X)\right]
        \end{aligned}
    \end{equation}
    and
    \begin{equation}
        \begin{aligned}
            \Lc_\sigma''(\Ec; \psi_1,\psi_2) =& \mathbb{E}\left[(\psi_1(X + Z) - \psi_1(X))(\psi_2(X+Z) - \psi_2(X))\right] \\
            &+ \lambda\mathbb{E}\left[\psi_1(X)\psi_2(X)\right].
        \end{aligned}
    \end{equation}
    Moreover, $\Lc_\sigma'(\Ec)$ and $\Lc_\sigma''$ are in fact the Frech\'et derivatives of $\Lc_\sigma$.
    For $\psi\in L^2(\mu_Y + \mu_X)$ we have by Young's inequality in the form $2ab \leq \delta a^2 + \tfrac{1}{\delta}b^2$
    \begin{equation}
        \begin{aligned}
            \Lc_\sigma''(\Ec; \psi,\psi) \geq& (1-\delta)\|\psi\|_{L^2(\mu_Y)}^2 + (1-\frac{1}{\delta})\|\psi\|_{L^2(\mu_X)}^2 + \lambda \|\psi\|_{L^2(\mu_X)}^2\\
            \geq& (1-\delta)\|\psi\|_{L^2(\mu_Y)}^2 + (1+\lambda-\frac{1}{\delta})\|\psi\|_{L^2(\mu_X)}^2.
        \end{aligned}
    \end{equation}
    yielding strict convexity upon choosing any $\delta\in (\tfrac{1}{1+\lambda},1)$.
    Therefore, $\Lc_\sigma$ admits a unique minimizer in $L^2(\mu_Y + \mu_X)$.
    
    For the optimality conditions, equating $\Lc_\sigma'(\Ec)=0$ yields that for every $\psi$
    \begin{equation}\label{eq:optimality_variational}
        \begin{aligned}
            0 
            =& \E\left[(\Ec(Y) - \Ec(X) - \phi_\sigma(Z))(\psi(Y) - \psi(X))\right] + \lambda\mathbb{E}\left[\Ec(X)\psi(X)\right]\\
            =& \E\left[(\Ec(Y) - \Ec(X) - \phi_\sigma(Z))\psi(Y)\right] + \mathbb{E}\left[\big((1+\lambda) \Ec(X) - \Ec(Y) + \phi_\sigma(Z)\big)\psi(X)\right]\\
            =& \E\left[\E\left[\Ec(Y) - \Ec(X) - \phi_\sigma(Z)\;\middle|\; Y=Y\right]\psi(Y)\right] \\
            &+ \mathbb{E}\left[\mathbb{E}\left[(1+\lambda) \Ec(X) - \Ec(Y) + \phi_\sigma(Z)\;\middle|\;X=X\right]\psi(X)\right]\\
        \end{aligned}
    \end{equation}
    which we can rewrite as
    \begin{equation}
        \begin{aligned}
            0 =& \int \E\left[\Ec(Y) - \Ec(X) - \phi_\sigma(Z)\;\middle|\; Y=y\right]\psi(y)\dd \mu_Y(y) \\
            &+ \int \mathbb{E}\left[(1+\lambda) \Ec(X) - \Ec(Y) + \phi_\sigma(Z)\;\middle|\;X=x\right]\psi(x)\dd \mu_X(x)
        \end{aligned}
    \end{equation}
    since $\psi$ is arbitrary we obtain the desired optimality conditions $0 = (\Ec - A\Ec) \mu_Y + ((1+\lambda) \Ec - P\Ec) \mu_X$ where the right-hand side is understood as a signed measure.
\end{proof}

\subsection{Proof of~\cref{prop:empirical_data}}\label{proof:empirical_data}
\begin{proof}
    We have $\mu_Y\perp \mu_X$ and, thus,~\cref{cor:singular_measures} yields~\cref{eq:Ey_explicit}.
    Moreover, by~\cref{cor:singular_measures} for any $i$ we also have
    \begin{equation}
        (1+\lambda)a_\sigma(x_i) = \mathbb{E}\left[ F_\sigma(x_i+Z)\right].
    \end{equation}
    Inserting~\cref{eq:Ey_explicit} for $F_\sigma$ we obtain
    \begin{equation}
        (1+\lambda)a_\sigma(x_i) = \mathbb{E}\left[ \sum_{j} (a_\sigma(x_j)+ \phi_\sigma(x_i+Z-x_j))w_j(x_i+Z)\right]
    \end{equation}
    which is exactly~\cref{eq:linear_system}.
    The matrix $M$ is stochastic and symmetric with strictly positive entries implying that the spectral norm satisfies $\|M\|=1$ and, therefore,~\cref{eq:linear_system} admits a unique solution for every $\lambda>0$. 
    If $\lambda=0$ we note that $\ker(\id - M) = \hull\{\1\}$ by Perron-Frobenius and, since $M$ is symmetric $\range{\id-M} = \ker( \id - M)^\perp = \{\1\}^\perp$.
    Thus, $(\id - M): \{\1\}^\perp \to \{\1\}^\perp$ is bijective. 
    Denoting $z' = z+x_i$  and using that $\sum_iw_j(z')\gamma_\sigma(z'-x_i) = \gamma_\sigma(z'-x_j)$ we find
    \begin{equation}
        \begin{aligned}
            \1^\top b
            =& \sum_{i,j} \int \phi_\sigma(x_i+z-x_j)w_j(x_i+z)\gamma_\sigma(z)\dd z\\
            =& \sum_{i,j} \int \phi_\sigma(z'-x_j)w_j(z')\gamma_\sigma(z'-x_i)\dd z'\\
            =& \sum_{j} \int \phi_\sigma(z'-x_j)\gamma_\sigma(z'-x_j)\dd z'=0
        \end{aligned}
    \end{equation}
    where we used the zero mean property of $\phi_\sigma$. Thus, $b\in \{\1\}^\perp$ and~\cref{eq:linear_system} also admits a solution if $\lambda = 0$. Uniqueness of this solution modulo constant shifts follows from $\ker( \id - M) = \hull(\1)$.
\end{proof}

\subsection{Proof of~\cref{prop:SM_loss}}\label{proof:SM_loss}
\begin{proof}
    By Taylor expansion we have for any $x,z$ and some $\xi_{x,z}\in [0,1]$
    \begin{equation*}
        \begin{aligned}
            \Ec(x+z)-\Ec(x)
            = \nabla \Ec(x)\cdot z + \frac{1}{2}z^\top\nabla^2 \Ec(x) z 
            + \frac{1}{6}D^3\Ec(x)[z,z,z]
            + \frac{1}{4!}D^4\Ec(x+\xi_{x,z}z)[z,z,z,z]
        \end{aligned}
    \end{equation*}
    where the remainder grows at most polynomially in $x,z$ by~\cref{eq:derivative_bound}.
    Noting that by independence of $X,Z$ and symmetry of $\gamma_\sigma$, odd powers of $Z\sim\gamma_\sigma$ vanish in expectation, we have
    \begin{equation}
        \begin{aligned}
            \E[&|\Ec(X+Z)-\Ec(X) - \phi_\sigma(Z)|^2]\\
            =& \E[|\nabla \Ec(X)\cdot Z|^2 - \phi_\sigma(Z)Z^\top \nabla^2\Ec(X)Z + |\phi_\sigma(Z)|^2] + \Oc(\sigma^4)
        \end{aligned}
    \end{equation}
    where the $\Oc$-term depends on the growth of the derivatives of $\Ec$.
    Moreover,
    \begin{equation}
        \begin{aligned}
            \E[|\nabla \Ec(X)\cdot Z|^2]
            = \E[\nabla \Ec(X)^\top ZZ^\top \nabla \Ec(X)]
            =& \sigma^2\E[|\nabla \Ec(X)|^2].
        \end{aligned}
    \end{equation}
    Since the trace is invariant with respect to cyclic permutations we also get
    \begin{equation}
        \begin{aligned}
            \E[\phi_\sigma(Z)Z^\top \nabla^2\Ec(X)Z]
            = \trace\E[\phi_\sigma(Z) \nabla^2\Ec(X)ZZ^\top]
            = \trace\E[\nabla^2\Ec(X) \E[\phi_\sigma(Z) ZZ^\top]].
        \end{aligned}
    \end{equation}
    By~\cref{ass:phi} $\E[\phi_\sigma(Z) ZZ^\top]=2\sigma^2\id$ and we, thus, find
    \begin{equation}
        \begin{aligned}
            \E[\phi_\sigma(Z)Z^\top \nabla^2\Ec(X)Z]
            = 2\sigma^2\trace\E[\nabla^2\Ec(X)]
            = 2\sigma^2\E[\Delta \Ec(X)]
        \end{aligned}
    \end{equation}
    from which the result follows.
\end{proof}

\subsection{Proof of~\cref{thm:gamma_conv}}\label{proof:gamma_conv}
\begin{proof}
The proof relies on the direct method, that is, (1) deriving boundedness of the sequence of minimizers $(\Ec_\sigma)_\sigma$, (2) extracting a weakly convergent subsequence by precompactness, and (3) establishing that the limit is a minimzer of the (regularized) score matching loss by (weak) lower semi-continuity.

First we shift and rescale $\Lc_\sigma$. Indeed, inspired by~\cref{prop:SM_loss} consider the objective
\begin{equation}
    \begin{aligned}
        \Jc_\sigma(\Ec) 
        \coloneqq& \frac{\Lc_\sigma(\Ec) - \frac{1}{2}\E[|\phi_\sigma(Z)|^2]}{\sigma^2}\\
        =& \frac{1}{2\sigma^2} \E[ (\Ec(Y) - \Ec(X))^2] - \frac{1}{\sigma^2}\E[(\Ec(Y) - \Ec(X))\phi_\sigma(Z)] + \frac{\lambda}{2\sigma^2}\E[\Ec(X)^2].
    \end{aligned}
\end{equation}
The minimizers of $\Lc_\sigma$ and $\Jc_\sigma$ are identical.
We have by optimality $\Jc_\sigma(\Ec_\sigma)\leq \Jc_\sigma(0) = 0$.
Rearranging yields
\begin{equation}\label{eq:gamma_conv1}
    \E[ \frac{1}{2}(\Ec_\sigma(Y) - \Ec_\sigma(X))^2] + \frac{\lambda}{2}\E[\Ec_\sigma(X)^2]\leq \E[(\Ec_\sigma(Y) - \Ec_\sigma(X))\phi_\sigma(Z)].
\end{equation}
Note that, simply applying Young's inequality to the right-hand side leads to too crude of an estimate to bound the $L^2(\mu_X)$ norm of $\Ec_\sigma$ since we will send $\lambda\to 0$ afterward. To obtain a tighter bound we compute
\begin{equation}\label{eq:gamma_conv3}
    \begin{aligned}
        \E[(\Ec_\sigma(Y) - &\Ec_\sigma(X))\phi_\sigma(Z)]\\
        =& \iint (\Ec_\sigma(y) - \Ec_\sigma(x))\phi_\sigma(y-x) \gamma_\sigma(y-x) p_X(x)\dd x \dd y\\
        =& \frac{1}{2}\iint (\Ec_\sigma(y) - \Ec_\sigma(x))\phi_\sigma(y-x) \gamma_\sigma(y-x) \frac{p_X(x)-p_X(y)}{p_X(x)} p_X(x)\dd x\dd y\\
        \leq& \frac{1}{2}\bigg(\iint (\Ec_\sigma(y) - \Ec_\sigma(x))^2 \gamma_\sigma(y-x) p_X(x)\dd x\dd y\bigg)^{1/2} \\
        &\times\bigg(\iint \phi_\sigma(y-x)^2 \frac{(p_X(x)-p_X(y))^2}{p_X(x)^2}\gamma_\sigma(y-x)  p_X(x)\dd x\dd y\bigg)^{1/2}\\
        \leq& \frac{1}{4}\E[(\Ec_\sigma(Y)-\Ec_\sigma(X))^2] \\
        &+\frac{1}{4}\iint \phi_\sigma(y-x)^2\frac{(p_X(x)-p_X(y))^2}{p_X(x)^2} \gamma_\sigma(y-x) p_X(x)\dd x\dd y\\
    \end{aligned}
\end{equation}
where we used the anti-symmetry of the integral with respect to $x,y$ to obtain the second equality.
It remains to bound the second term. We have by the inequality $|1-\exp{x}|\leq \exp{|x|}|x|$
\begin{equation}\label{eq:gamma_conv5}
    \begin{aligned}
        |\frac{p_X(x)-p_X(y)}{p_X(x)}|
        = |1- \frac{p_X(y)}{p_X(x)}|
        =& |1-\exp{\log p_X(y)-\log p_X(x)}|\\
        \leq& \exp{|\log p_X(y)-\log p_X(x)|} |\log p_X(y)-\log p_X(x)|\\
    \end{aligned}
\end{equation}
and by $L$-smootheness we can bound
\begin{equation}
    |\log p_X(y)-\log p_X(x)|\leq |\nabla\log p_X(x)||x-y| + \frac{L}{2}|x-y|^2.
\end{equation}
Substituting $y = x+\sigma u$ it follows
\begin{equation}
    \begin{aligned}
        \iint &\phi_\sigma(y-x)^2\frac{(p_X(x)-p_X(y))^2}{p_X(x)^2} \gamma_\sigma(y-x) p_X(x)\dd x\dd y\\
        \leq& \iint 2\sigma^2(|\nabla\log p_X(x)|^2|u|^2 + \frac{L^2\sigma^2}{4}|u|^4)\exp{2\sigma|\nabla\log p_X(x)||u| + L\sigma^2|u|^2} \phi(u)^2 \gamma(u) p_X(x)\dd x\dd u \\
        =& \Oc(\sigma^2)
    \end{aligned}
\end{equation}
where the last equality follows from the Gaussian tails for $\sigma$ small enough and the linear growth of $\nabla\log p_X$.
Thus, 
\begin{equation}
    \begin{aligned}
        \iint &\phi_\sigma(y-x)^2 \gamma_\sigma(y-x) \big(\frac{p_X(x)-p_X(y)}{p_X(x)}\big)^2 p_X(x)\dd x\dd y
        = \Oc(\sigma^2).
    \end{aligned}
\end{equation}
Using this bound and inserting~\cref{eq:gamma_conv3} into~\cref{eq:gamma_conv1} and rearranging yields
\begin{equation}\label{eq:gamma_conv4}
    \E[ \frac{1}{4}(\Ec_\sigma(Y) - \Ec_\sigma(X))^2] + \frac{\lambda}{2}\E[\Ec_\sigma(X)^2]= \Oc(\sigma^2).
\end{equation}
In particular, $\E[(\Ec_\sigma(Y) - \Ec_\sigma(X))^2] = \Oc(\sigma^2)$ and $\E[\Ec_\sigma(X)^2] = \Oc(\tfrac{\sigma^2}{\lambda})$. 

\paragraph{Case 1: $\lambda_\sigma =\lambda_0 \sigma^2$}
In this case,~\cref{eq:gamma_conv4} directly yields boundedness of $\E[\Ec_\sigma(X)^2]$.
Consequently, by taking a subsequence we get $\Ec_\sigma\rightharpoonup \hat \Ec$ in $L^2(\mu_X)$ for some $\hat\Ec\in L^2(\mu_X)$. Now we claim that $\hat \Ec$ is, indeed, weakly differentiable. Let $\xi\in C^2_c(\R^{d})$, $\chi_R\in C^\infty_c(\R^{d})$ a smooth cutoff function such that $0\leq \chi_R\leq 1$ and $\chi_R(u)=1$ for $|u|\leq R$, $\chi_R(u)=0$ for $|u|\geq R+1$ and $\psi(x,u) = \xi(x)\chi_R(u)$. We have
\begin{equation}
    \begin{aligned}
        \iint &\frac{\psi(x-\sigma u,u)p_X(x-\sigma u) - \psi(x,u)p_X(x)}{\sigma}u_i\Ec_\sigma(x) \gamma(u)\dd x \dd u\\
        =& \iint \frac{\Ec_\sigma(x+\sigma u)-\Ec_\sigma(x)}{\sigma}u_i\psi(x,u) \gamma(u)p_X(x)\dd x \dd u\\
        \leq& \frac{1}{\sigma}\bigg(\E[(\Ec_\sigma(Y) - \Ec_\sigma(X))^2]\bigg)^{1/2}
        \bigg(\iint u_i^2\psi(x,u)^2 \gamma(u)p_X(x)\dd x \dd u\bigg)^{1/2}\\
        \to& \frac{1}{\sigma}\bigg(\E[(\Ec_\sigma(Y) - \Ec_\sigma(X))^2]\bigg)^{1/2}
        \bigg(\int u_i^2 \gamma(u)\dd u\int \xi(x)^2p_X(x)\dd x \bigg)^{1/2}
    \end{aligned}
\end{equation}
as $R\to \infty$.
For $\sigma\to 0$ the right-hand side is bounded by $C\|\xi\|_{L^2(\mu_X)}$ for some constant $C>0$.\footnote{For the right-hand side the order of the limits $\sigma\to 0$ and $R\to \infty$ does not matter as we separate the $\sigma$ and $R$ dependent terms.} The left-hand side, on the other hand, converges for $\sigma\to 0$ to
\begin{equation}
    \begin{aligned}
        -\iint &\nabla_x(p_X(x)\psi(x,u))\cdot u u_i\hat \Ec(x)\gamma(u)\dd x \dd u\\
        &= -\int u_i u\chi_R(u)\gamma(u)\dd u \int \partial_i(p_X(x) \xi(x))\hat \Ec(x)\dd x
    \end{aligned}
\end{equation}
by the compact supports of $\xi$, $\chi_R$ and dominated convergence together with boundedness and weak convergence of $\Ec_\sigma$ in $L^2(\mu_X)$. 
Then letting also $R\to \infty$ yields
\begin{equation}
    \begin{aligned}
        -\iint &\nabla_x(p_X(x)\psi(x,u))\cdot u u_i\hat \Ec(x) \phi(u)\gamma(u)\dd x \dd u\\
        &\to - \int \partial_i(p_X(x) \xi(x))\hat \Ec(x)\dd x.
    \end{aligned}
\end{equation}
Note here it was beneficial to add the factor $u_i$ in the integrand as otherwise the limit would have been zero by symmetry of the standard Gaussian distribution.
It follows that the mapping
\begin{equation}
    \xi \mapsto \int \partial_i(p_X(x) \xi(x))\hat \Ec(x)\dd x
\end{equation}
is a bounded linear functional with respect to the $L^2(\mu_X)$-norm and can therefore be extended to $L^2(\mu_X)$ by density. By Riesz representation, there exists a unique $g\in L^2(\mu_X)$ such that
\begin{equation}
    \begin{aligned}
        \int \partial_i(p_X(x) \xi(x))\hat \Ec(x)\dd x 
        = -\int g(x)\xi(x) p_X(x)\dd x.
    \end{aligned}
\end{equation}
Moreover, inserting $\xi = \tilde \xi/p_X\in C^2_c$ for arbitrary $\tilde\xi\in C^\infty_c$ and noting that by the properties of $p_X$ we also have that $L^2(\mu_X)\subset L^1_{loc}(\R^d)$ it follows in the weak sense $g=\partial_i\hat \Ec$.
Note that we also have by~\cref{eq:gamma_conv4} that
\begin{equation}
    \begin{aligned}
        (x,u)\mapsto \frac{\Ec_\sigma(x+\sigma u)-\Ec_\sigma(x)}{\sigma}
    \end{aligned}
\end{equation}
is bounded in $L^2(\mu_X\otimes \gamma)$ and, thus, we can take yet another subsequence weakly converging to a limit say $H(x,u)$. We claim that $H(x,v)=\nabla\hat \Ec(x)\cdot u$. Let $\psi(x,u)\in C^\infty_c(\R^{2d})$ arbitrary. As above we compute
\begin{equation}\label{eq:gamma_conv2}
    \begin{aligned}
        \iint &H(x,u)\psi(x,u)\gamma(u)p_X(x)\dd x\dd u\\
        &= \lim_\sigma \iint \frac{\Ec_\sigma(x+\sigma u)-\Ec_\sigma(x)}{\sigma}\psi(x,u)\gamma(u)p_X(x)\dd x\dd u\\
        &= - \lim_\sigma \iint \frac{\psi(x,u) p_X(x)-\psi(x-\sigma u,u) p_X(x-\sigma u)}{\sigma}\Ec_\sigma(x)\gamma(u)\dd x\dd u\\
        &= - \iint \nabla_x (\psi(x,u)p_X(x))\cdot u \hat \Ec(x)\gamma(u)\dd x\dd u\\
        &= \iint \psi(x,u)p_X(x) u\cdot \nabla\hat\Ec(x)\gamma(u)\dd x\dd u.
    \end{aligned}
\end{equation}
Since this is true for any $\psi$, we have $H(x,u)=  u\cdot \nabla\hat \Ec(x)$ $\mu_X\otimes \gamma$-a.s. Since $\|\cdot\|_{L^2(\mu_X\otimes \gamma)}$ is trivially continuous and convex in $L^2(\mu_X\otimes \gamma)$, and therefore also weakly lower semi-continuous, the weak $L^2(\mu_X\otimes \gamma)$-convergence $\tfrac{\Ec_\sigma(x+\sigma u)-\Ec_\sigma(x)}{\sigma}\rightharpoonup \nabla \hat \Ec(x)\cdot u$
then implies
\begin{equation}
    \begin{aligned}
        \int |\nabla \hat \Ec(x)|^2 p_X(x)\dd x 
        =& \iint \nabla \hat \Ec(x)^\top uu^\top \nabla \hat \Ec(x) \gamma(u) p_X(x)\dd x \dd u\\
        =&\iint |\nabla \hat \Ec(x)\cdot u|^2\gamma(u) p_X(x)\dd x \dd u\\
        \leq& \liminf_\sigma \E\left[\frac{(\Ec_\sigma(X+\sigma U)-\Ec_\sigma(X))^2}{\sigma^2}\right].
    \end{aligned}
\end{equation}
Similarly we have for the linear term in $\Jc_\sigma(\Ec_\sigma)$
\begin{equation}
    \begin{aligned}
        \frac{1}{\sigma^2}\E[&(\Ec_\sigma(Y) - \Ec_\sigma(X))\phi_\sigma(Z)]\\
        =& \frac{1}{2}\iint \frac{\Ec_\sigma(y) - \Ec_\sigma(x)}{\sigma}\phi_\sigma(y-x) \gamma_\sigma(y-x) \frac{p_X(x)-p_X(y)}{\sigma}\dd x\dd y\\
        =& \frac{1}{2}\iint \frac{\Ec_\sigma(x+\sigma u) - \Ec_\sigma(x)}{\sigma}\phi(u) \gamma(u) \frac{p_X(x)-p_X(x+\sigma u)}{\sigma p_X(x)}p_X(x)\dd x\dd u\\
        \to& -\frac{1}{2}\iint 
        \nabla\hat \Ec(x)\cdot u
        \phi(u) \gamma(u) \nabla \log p_X(x)\cdot u p_X(x)\dd x\dd u\\
        =& -\int 
        \nabla\hat \Ec(x)\cdot \nabla \log p_X(x) p_X(x)\dd x.
    \end{aligned}
\end{equation}
where the convergence follows using again the bound~\cref{eq:gamma_conv5} and dominated convergence together with weak convergence of $\tfrac{\Ec_\sigma(x+\sigma u) - \Ec_\sigma(x)}{\sigma}$. Now let $\mathcal{G}\in C^\infty_c(\R^d)$ be arbitrary. Then in total we obtain
\begin{equation}
    \begin{aligned}
        \Lc_{\SM}&(\hat\Ec) + \frac{\lambda_0}{2}\E[|\hat \Ec(X)|^2] \\
        =& \E[\frac{1}{2}|\nabla \hat \Ec(X)|^2 +
        \nabla\hat \Ec(X)\cdot \nabla \log p_X(X)] + \frac{\lambda_0}{2}\E[|\hat \Ec(X)|^2] \\
        \underset{(i)}{\leq}& \liminf_{\sigma} \Jc_\sigma(\Ec_\sigma) \\
        \leq& \limsup_{\sigma} \Jc_\sigma(\Ec_\sigma) \\
        \underset{(ii)}{\leq}& \limsup_{\sigma} \Jc_\sigma(\mathcal{G}) \\
        \underset{(iii)}{=}& \Lc_{\SM}(\mathcal{G}) + \frac{\lambda_0}{2}\E[|\mathcal{G}(X)|^2].
    \end{aligned}
\end{equation}
where $(i)$ follows from the convergences proven above, $(ii)$ from optimality of $\Ec_\sigma$, and $(iii)$ from~\cref{prop:SM_loss}. Since $\mathcal{G}\in C^\infty_c$ was arbitrary, $C^\infty_c$ is dense in $H^1(\mu_X)$ and 
\begin{equation}\label{eq:sm_loss_aux}
    \mathcal{G}\mapsto \Lc_{\SM}(\mathcal{G}) + \frac{\lambda_0}{2}\E[|\mathcal{G}(X)|^2]
\end{equation}
is continuous in $H^1(\mu_X)$ this implies that $\hat\Ec$ is, indeed, the unique minimzer of~\cref{eq:sm_loss_aux}.
Convergence of the original sequence $(\Ec_\sigma)_\sigma$ follows from the fact that every subsequence admits a convergent subsequence with limit $\hat \Ec = \hat \Ec_{\SM}$.\footnote{Note that the latter limit is unique.}

\paragraph{Case 2: $\tfrac{\lambda_\sigma}{\sigma^2}\to 0$}
In this case we cannot infer boundedness of $\|\Ec_\sigma\|_{L^2(\mu_X)}$ from~\cref{eq:gamma_conv4}. However, as shown in~\cref{lemma:poincare}, the Poincar\'e inequality of $\mu_X$ implies a non-local Poincar\'e inequality in the spirit of~\cite{ponce2004estimate}. That is, we have for some $C_P>0$
\begin{equation}
    \int |\Ec_\sigma - \bar \Ec_\sigma|^2\dd \mu_X \leq C_P \int \frac{(\Ec_\sigma(x+\sigma u) - \Ec_\sigma(x))^2}{\sigma^2}\gamma (u) p_X(x) \dd u \dd x.
\end{equation}
Moreover note that~\cref{eq:optimality_variational} with $\psi \equiv 1$ implies $\bar \Ec_\sigma = \int \Ec_\sigma\dd \mu_X=0$. Thus, once again we obtain $\|\Ec_\sigma\|_{L^2(\mu_X)}$ is bounded and the remaining proof is analogous to case 1 noting that the minimizers of $\Lc_\SM$ are exactly the functions $-\log p_X(x) + c$ for constants $c\in \R$ and since $\Ec_\sigma$ is zero mean, we have that it converges exactly to the minimizer of $\Lc_\SM$ with zero mean, that is, to $-\log p_X(x) + \int \log p_X\dd \mu_X$.
\end{proof}

\subsection{Manifold setting}\label{appendix_manifold}
We recall for convenience that $\Ec_\sigma$ is characterized by
\begin{equation}\label{eq:OC_manifold}
    \begin{cases}
        F_\sigma(y) = \E[a_\sigma(X) + \phi_\sigma(y-X)\;|\; Y=y]\quad &\text{$\mu_Y$-a.e. $y$}\\
        a_\sigma(x) = (1+\lambda_\sigma)^{-1}\E[F_\sigma(x+Z)]\quad &\text{$\mu_X$-a.e. $x$}.
    \end{cases}
\end{equation}
\paragraph{Notation}
We introduce some notation that is similar but slightly deviates from~\cref{eq:operators_OC1}.
Define
\begin{equation}
    \begin{aligned}
        Q_\sigma f(y) &\coloneqq \E[f(X)\;|\; Y=y]\\
        P_\sigma f(x) &\coloneqq \E[f(x+Z)]\\
        T_\sigma &\coloneqq P_\sigma Q_\sigma.
    \end{aligned}
\end{equation}
Moreover, we write
\begin{equation}
    q_\sigma(y) = \mu_X*\gamma_\sigma(y) = \int \gamma_\sigma(y-x)p_X(x)\dd \vol_\Mc(x)
\end{equation}
for the density of the noisy $Y=X + Z$. Next, we denote
\begin{equation}
    h_\sigma(y) = \E[\phi_\sigma(y-X)\;|\; Y=y],\quad b_\sigma = P_\sigma h_\sigma.
\end{equation}
Then,~\cref{eq:OC_manifold} can be compactly written as the operator equation
\begin{equation}
    \begin{aligned}
        F_\sigma &= Q_\sigma a_\sigma + h_\sigma\\
        (1+\lambda_\sigma - T_\sigma)a_\sigma &= b_\sigma.
    \end{aligned}
\end{equation}
Moreover, as shown in~\cref{lemma:OPs} below, it holds true that $Q_\sigma:L^2(\mu_X)\to L^2(\mu_X)$ is bounded and $T_\sigma:L^2(\mu_X)\to L^2(\mu_X)$ is self-adjoint and admits a spectral gap, specifically, there exist $C_1,C_2>0$ such that for all $f$ with $\int f\dd\mu_X=0$
\begin{equation}
    \inner{f}{(\id - T_\sigma)f}_{L^2(\mu_X)}\geq C_1(1-\exp{-C_2\sigma^2})\|f\|_{L^2(\mu_X)}^2.
\end{equation}
\paragraph{Local coordinates}
In the following we will compute various integrals over $\Mc$ for which we will resort to exponential coordinates.

First, by~\cref{ass:manifold} there exists an $\epsilon$-neighborhood of $\Mc$, that is, $\Mc_\epsilon \coloneqq \{y\in\R^d\;|\; \exists x\in \Mc:\; |y-x|<\epsilon\}$ such that for any $y\in\Mc_\epsilon$ the projection onto $\Mc$
\begin{equation}
    \pi_\Mc(y) \coloneqq \argmin_{x\in\Mc}|y-x|^2
\end{equation}
is uniquely defined.
Let $y\in \Mc_\epsilon$ arbitrary. 
Denote $\hat x = \pi_\Mc(y)$. Then, locally the exponential map $\expM{\hat x}{v}$ defines a diffeomorphism~\cite[Lemma 5.10]{lee2006riemannian} and we can use the coordinates
\begin{equation}
    \begin{aligned}
        x: B_\delta(0) &\to \Mc\\
        x(v) &= \expM{\hat x}{v}
    \end{aligned}
\end{equation}
where $B_\delta(0)\subset T_{\hat x}\Mc$ and $\delta>0$ can be chosen uniformly over $\Mc$ by~\cref{ass:manifold}.
A Taylor expansion of the exponential map yields for $x(v)$~\cite[Section 3]{monera2014taylor}
\begin{equation}\label{eq:exp_taylor}
    x(v) = \hat{x} + v + \frac{1}{2}\2(v,v) + \Oc(|v|^3)
\end{equation}
where $\2$ denotes the second fundamental form and the $\Oc$-term is uniform over $\hat x$ due to~\cref{ass:manifold}.

In the following for various functions $f\in L^1(\mu_X)$ we will deal with integrals of the form 
\begin{equation*}
    \int_\Mc f(x) \gamma_\sigma(y-x) p_X(x) \dd \vol_\Mc(x), \quad\text{respectively, }\quad \frac{1}{q_\sigma(y)}\int_\Mc f(x) \gamma_\sigma(y-x) p_X(x) \dd \vol_\Mc(x).
\end{equation*}
It is then sufficient to consider the integral over a single local chart located at $\hat x = \pi_\Mc(y)$ as the remainder of the integral(s) will be exponentially small for $\sigma\to 0$ due to the Gaussian weight. In particular, we can choose restrict to a domain of integration $B_\delta(0)$ with $\delta = \sigma^r$ for some $r<1$.\footnote{As long as $r<1$, the remainder, that is, the integral $\int_{\Mc\setminus x(B_\delta(0))}...\dd \vol_\Mc(x)$ will vanish at an exponential rate.} In this local chart we have
\begin{equation}
    \int
    f(x) \gamma_\sigma(y-x) p_X(x) \dd \vol_\Mc(x)
    = \int
    f(x(v)) \gamma_\sigma(y-x(v)) p_X(x(v)) \sqrt{\det \inner{\partial_i}{\partial_j}} \dd v.
\end{equation}
Taylor expansion and the fact that $\2(v,v)\perp T_{\hat x}\Mc$ yield
\begin{equation}
    \begin{aligned}
        f(x(v)) 
        &= f(\hat x) + \nabla_\Mc f(\hat x)\cdot v + \frac{1}{2} v^\top \nabla^2_\Mc f(\hat x) v + \Oc(|v|^3)\\
    \end{aligned}
\end{equation}
where $\nabla_\Mc$ denotes the gradient on the manifold and $\nabla_\Mc^2$ is obtained by applying the Levi-Civita connection to the gradient.
For the volume element we note that by Taylor expansion
\begin{equation}
    \partial_i = e_i + \2 (v,e_i) + \Oc(|v|^2)
\end{equation}
where $e_i$ denotes an orthonormal basis in $T_{\hat x}\Mc$ and since $\2 (v,e_i) \perp T_{\hat x}\Mc$, it follows
$\sqrt{\det \inner{\partial_i}{\partial_j}} = 1 + \Oc(|v|^2)$. To expand the Gaussian factor we first note that by~\cref{eq:exp_taylor} and $y-\hat x \perp T_{\hat x}\Mc$
\begin{equation}\label{eq:square_expansion}
    \begin{aligned}
        |y - x(v)|^2 
        =& |y-\hat x|^2 + |v|^2 - \langle y-\hat x, \2(v,v)\rangle + \underbrace{\langle v, \2(v,v)\rangle}_{=0} + \Oc(|y-\hat x||v|^3) + \Oc(|v|^4)\\
        =& |y-\hat x|^2 + v^\top (\id - S) v+ \Oc(\rho|v|^{3} + |v|^4)
    \end{aligned}
\end{equation}
where we introduce notation $\rho=|y-\hat x|$ and the matrix $S_{i,j} = \langle y-\hat x, \2(e_i,e_j)\rangle$. Using the same reasoning as above for the local chart we will restrict $y$ to $|y-\pi_\Mc(y)|\leq \sigma^r$. In particular, note that $|v^\top S v|\leq |y-\hat x|\|\2\||v|^2$ meaning that $(\id - S)\succ 0$ if $|y-\hat x|<\|\2\|^{-1}$.
As a consequence we have
\begin{equation}
    \begin{aligned}
        \gamma_{\sigma}(y-x(v)) = \frac{1}{(2\pi \sigma^2)^{d/2}} \exp{-\frac{|y-\hat x|^2}{2\sigma^2}} \exp{-\frac{v^\top (\id-S)v}{2\sigma^2}} \exp{R}
    \end{aligned}
\end{equation}
for an appropriate remainder $R$.
Using that $|\exp{R} - (1+R)|\leq \exp{|R|}|R|^2$ we can estimate
\begin{equation}
    \begin{aligned}
        \gamma_{\sigma}(y-x(v))
        =& \frac{1}{(2\pi \sigma^2)^{d/2}}\exp{-\frac{|y-\hat x|^2}{2\sigma^2}} \exp{-\frac{v^\top (\id-S)v}{2\sigma^2}}\\
        &\bigg(1 + 
        \underbrace{\frac{\Oc(\rho|v|^3 + |v|^4)}{2\sigma^2}}_{(*)}
        +
        \underbrace{\Oc\big(\frac{\rho^2|v|^6 + |v|^8}{\sigma^4}\exp{\frac{\Oc(\rho|v|^3 + |v|^4)}{2\sigma^2}}\big)}_{(**)}
        \bigg)
    \end{aligned}
\end{equation}
In integrals over $v$ the terms in $(*)$ and $(**)$ will yield multiplicative errors bounded by $\Oc(\rho\sigma + \sigma^2)$ since in the chart $\rho|v| + |v|^2\lesssim \sigma^{2r}$ and, thus, the remaining Gaussian can be dominated.

After these preparations we begin by proving some properties of the operators $T_\sigma$ and $Q_\sigma$.
\begin{lemma}\label{lemma:OPs}
    The operator $Q_\sigma:L^2(\mu_X)\to L^2(\mu_X)$ is bounded uniformly as $\sigma\to 0$.\footnote{Note that here $Q_\sigma$ is considered as an operator mapping into $L^2(\mu_X)$ instead of $L^2(\mu_Y)$.} The operator $T_\sigma:L^2(\mu_X)\to L^2(\mu_X)$ is self-adjoint and satisfies for some constants $C_1,C_2>0$ and all $f\in L^2(\mu_X)$ with $\int f\dd \mu_X=0$
    \begin{equation}
        \inner{f}{(\id-T_\sigma)f}_{L^2(\mu_X)}\geq C_1\left(1-\exp{-C_2\sigma^2}\right) \|f\|_{L^2(\mu_X)}^2.
    \end{equation}
\end{lemma}
\begin{proof}
    Jensen's inequality together with the symmetry of $\gamma_\sigma$ yields that 
    \begin{equation}
        \begin{aligned}
            \|Q_\sigma f\|_{L^2(\mu_X)}^2
            =& \int \bigg(\int f(x) \frac{\gamma_\sigma(x'-x)p_X(x)\dd \vol_\Mc(x)}{q_\sigma(x')}\bigg)^2 p_X(x')\dd \vol_\Mc(x')\\
            \leq& \iint |f(x)|^2 \frac{\gamma_\sigma(x'-x)p_X(x)\dd \vol_\Mc(x)}{q_\sigma(x')} p_X(x')\dd \vol_\Mc(x')\\
            =& \int |f(x)|^2 \bigg(\int  \frac{\gamma_\sigma(x'-x)}{q_\sigma(x')} p_X(x')\dd \vol_\Mc(x')\bigg)p_X(x)\dd \vol_\Mc(x).
        \end{aligned}
    \end{equation}
    The inner integral is bounded uniformly with respect to $\sigma$ and $x$. Indeed, since $x'\in \Mc$ we have for the projection $\pi_\Mc(x')=x'$ and the denominator can, therefore, be estimated as
    \begin{equation}\label{eq:q_sigma_expansion}
        \begin{aligned}
            q_\sigma(x')
            =& \int \gamma_\sigma(x'-x)p_X(x) \dd \vol_\Mc(x)\\
            =& \int \gamma_\sigma(x'-x)(p_X(x') + \nabla_\Mc p_X(x') v + \Oc(|v|^2)) (1+\Oc(|v|^2)) \dd v\\
            =& (2\pi)^{-\tfrac{d-k}{2}}\sigma^{-(d-k)}\det(\id-S)^{-1/2} \big(p_X(x') + \Oc(\rho\sigma + \sigma^2)\big)
        \end{aligned}
    \end{equation}
    where we used that the integral over the first order terms in $v$ vanish due to the zero mean of the Gaussian distribution. Note that this is actually only the case when integrating $v$ over the full space $\R^k$, however, the error we make is exponentially small\footnote{as in $\exp{-c/\sigma^2}$ for some $c>0$} due to the Gaussian density and can, therefore, be included in the $\Oc(\sigma^2)$ term.
    Expanding $\gamma_\sigma(x'-x)$ around $x$ in the enumerator then yields 
    \begin{equation}
        \begin{aligned}
            \int\frac{\gamma_\sigma(x'-x)}{q_\sigma(x')} p_X(x')\dd \vol_\Mc(x')
            = 1+ \Oc(\sigma^2).
        \end{aligned}
    \end{equation}
    Thus, we find for some $C>0$ and $\sigma\to 0$
    \begin{equation}
        \begin{aligned}
            \|Q_\sigma f\|_{L^2(\mu_X)}^2
            \leq C \int |f(x)|^2 p_X(x)\dd \vol_\Mc(x) = C\|f\|_{L^2(\mu_X)}^2.
        \end{aligned}
    \end{equation}
    For the operator $T_\sigma$ note that for any $f,g$
    \begin{equation}
        \begin{aligned}
            \langle g, &(\id - T_\sigma) f\rangle_{\mu_X} \\
            =& \int g(x) \bigg(f(x) -\int \frac{\int f(x') \gamma_\sigma(y-x')\dd \mu_X(x')}{q_\sigma(y)}\gamma_\sigma(y-x) \dd y \bigg)\dd \mu_X(x)\\
            =& \iiint \frac{g(x)(f(x)-f(x'))\gamma_\sigma(y-x')}{q_\sigma(y)}\gamma_\sigma(y-x) \dd y \dd \mu_X(x)\dd \mu_X(x')\\
            =& \frac{1}{2}\iiint \frac{(g(x)-g(x'))(f(x)-f(x'))\gamma_\sigma(y-x')}{q_\sigma(y)}\gamma_\sigma(y-x) \dd y \dd \mu_X(x)\dd \mu_X(x')\\
            =& \frac{1}{2}\iint (g(x)-g(x'))(f(x)-f(x')) \bigg(\int \frac{\gamma_\sigma(y-x')\gamma_\sigma(y-x)}{q_\sigma(y)} \dd y\bigg) \dd \mu_X(x)\dd \mu_X(x')
        \end{aligned}
    \end{equation}
    which shows self-adjointness by symmetry.
    To derive a lower bound of the inner product, we have to investigate the kernel
    \begin{equation}\label{eq:symmetric_heat_kernel}
        R_\sigma (x,x')\coloneqq \int \frac{\gamma_\sigma(y-x')\gamma_\sigma(y-x)}{q_\sigma(y)} \dd y.
    \end{equation}
    First, by~\cref{eq:q_sigma_expansion} together with the compact support of $\Mc$ and smoothness of $p_X$ we can upper-bound the denominator by
    \begin{equation}
        q_\sigma(y)\leq C\sigma^{-(d-k)}
    \end{equation}
    with an absolute constant $C>0$. Inserting this bound and integrating~\cref{eq:symmetric_heat_kernel} yields
    \begin{equation}
        R_\sigma (x,x')\geq C\sigma^{-k}\exp{-\frac{|x-x'|^2}{4\sigma^2}}.
    \end{equation}
    Note that it always holds $|x-x'|\leq d_\Mc(x,x')$ where $d_\Mc$ is the intrinsic distance on the manifold. Let us denote the transition density of the heat kernel on the manifold after time $\sigma^2$ as $p_\sigma(x,y)$, that is, $p_\sigma(x,y)$ is the transition density of the Markov kernel $\exp{\sigma^2\Delta_{\mu_X}}$ with the weighted Laplace-Beltrami operator $\Delta_{\mu_X}$ on $\Mc$. By~\cite[Corollaries 5.15, 5.16]{grigoryan2009heat}\footnote{Note that in the notation of \cite[Corollaries 5.15]{grigoryan2009heat} we have $\inf_{x\in\Mc}r(x)>0$ by compactness.} we have for some $C,\alpha>0$ the Gaussian bound
    \begin{equation}
        p_\sigma(x,x')
        \leq C\sigma^{-k}\exp{-\frac{d_\Mc(x,y)^2}{\alpha\sigma^2}}
    \end{equation}
    and, thus,
    \begin{equation}
        \begin{aligned}
            \langle f, (\id-T_\sigma)f\rangle \geq& C\sigma^{-k}\int (f(x)-f(x'))^2\exp{-\frac{d_\Mc(x,x')^2}{4\sigma^2}}\dd \mu_X(x)\dd \mu_X(x')\\
            \geq& C\int (f(x)-f(x'))^2p_{2\sigma/\sqrt{\alpha}}(x,x')\dd \mu_X(x)\dd \mu_X(x')\\
            =& C\inner{f}{\left(\id - \exp{\tfrac{4\sigma^2}{\alpha} \Delta_{\mu_X}}\right)f}_{\mu_X}
        \end{aligned}
    \end{equation}
    where we used the symmetry of the heat kernel~\cite[Theorem 7.13]{grigoryan2009heat} for the last inqeuality.
    Under~\cref{ass:manifold}, $\Delta_\Mc$ always admits a spectral gap~\cite[Corollary 10.12]{grigoryan2009heat}. Denote the first non-zero eigenvalue as $-\lambda_1$. Then the largest non-zero eigenvalue of $\exp{\frac{4\sigma^2}{\alpha}\Delta_{\mu_X}}$ is $\exp{-\frac{4\sigma^2}{\alpha}\lambda_1}$ and we obtain for $f$ with $\int f\dd \mu_X=0$
    \begin{equation}
        \begin{aligned}
            \langle f, (\id-T_\sigma)f\rangle \geq& C\left(1-\exp{-\tfrac{4\sigma^2}{\alpha}\lambda_1}\right)\|f\|_{L^2(\mu_X)}^2.
        \end{aligned}
    \end{equation}
\end{proof}
Similary to the fully supported case, we can also derive expansions the optimality conditions~\cref{eq:OC_manifold} with respect to $\sigma$.

\begin{proposition}\label{prop:expansions}
    Choose $\phi(u) = |u|^2-d$. Let $f\in C^\infty_c(\R^d)$. Then as $\sigma\to 0$ we have the expansions
    \begin{equation}
        \begin{aligned}
            T_\sigma f(x) = f(x) + \sigma^2(\nabla_\Mc f(x)\cdot \nabla_\Mc \log p_X(x) + \Delta_\Mc f(x)) + o(\sigma^2)
        \end{aligned}
    \end{equation}
    and
    \begin{equation}
        b_\sigma = \sigma^2 \frac{\Delta_\Mc p_X}{p_X} + o(\sigma^2).
    \end{equation}
    The $o$-terms are uniform over $\Mc$ but depend on $f$ respectively its derivatives.
\end{proposition}
\begin{proof}
    Since $T_\sigma = P_\sigma Q_\sigma$ we begin with an expansion of the operator $Q_\sigma$. We have
    \begin{equation}
        \begin{aligned}
            Q_\sigma f(y) = \frac{1}{q_\sigma(y)}\int f(x) \gamma_\sigma(y-x)p_X(x)\dd \vol_\Mc(x).
        \end{aligned}
    \end{equation}
    Inserting the parametrization via the exponential map and Taylor expanding first only $f$ at $\hat x$ yields
    \begin{equation}\label{eq:Q_expansion}
        \begin{aligned}
            Q_\sigma &f(y)
            =\frac{\int f(x) \gamma_\sigma(y-x)p_X(x)\dd \vol_\Mc(x)}{q_\sigma(y)}\\
            =&f(\hat x) + \frac{\int (\nabla_{\Mc} f(\hat x)\cdot v + \frac{1}{2}v^\top\nabla^2_\Mc f(\hat x) v + \Oc(|v|^3))\gamma_\sigma(y-x(v))p_X(x(v))\sqrt{\det \inner{\partial_i}{\partial_j}}\dd v}{q_\sigma(y)}.
        \end{aligned}
    \end{equation}
    Inserting Taylor expansions for the other terms, the numerator integrates to
    \begin{equation}
        \begin{aligned}
            &\sigma^{-(d-k)}\det(\id-S)^{-1/2}\exp{-\frac{|y-\hat x|^2}{2\sigma^2}} \\
            &\times(\sigma^{2} \nabla_\Mc f(\hat x)^\top (\id-S)^{-1}\nabla_\Mc p_X(\hat x) + \frac{1}{2}\sigma^2 \trace((\id-S)^{-1}\nabla_\Mc^2 f(\hat x)) p_X(\hat x) + \Oc(\rho\sigma^2+\sigma^3))
        \end{aligned}
    \end{equation}
    where we used again that by symmetry of the Gaussian distribution integrands with odd powers of $v$ vanish. 
    For the denominator we have already derived an expansion in~\cref{eq:q_sigma_expansion}.
    Combining both we obtain
    \begin{equation}\label{eq:expansion_Q}
        \begin{aligned}
            Q_\sigma f(y)
            =& f(\hat x) + \sigma^2 (\nabla_\Mc f(\hat x)\cdot \nabla_\Mc \log p_X(\hat x) + \frac{1}{2}\Delta_\Mc f(\hat x)) + \Oc(\rho\sigma^2+\sigma^3).
        \end{aligned}
    \end{equation}
    In order to derive an expansion of $T_\sigma = P_\sigma Q_\sigma$ we would like to insert~\cref{eq:expansion_Q}. Note that $P_\sigma g(x) = \E[g(Y)|X=x]$ requires us to integrate $y$ over all of $\R^d$, however, the expansion~\cref{eq:expansion_Q} $y\in \Mc_\epsilon$ where the projection $\pi_\Mc$ is well-defined. 
    Luckily, as $\sigma\to 0$ the integral over $y\in \Mc_\epsilon^c$ vanishes exponentially fast as long as $\rho = \Oc(\sigma^r)$ for some $r\in (0,1)$ due to the Gaussian weights so that we may restrict the analysis to $y\in \Mc_{\sigma^r}$.\footnote{Recall that this is the same argument that was used to restrict to a single local chart.}
    Again a Taylor expansion yields for $x+\sigma u\in \Mc_{\sigma^r}$ and any smooth $g$
    \begin{equation}
        g(\pi_\Mc(x+\sigma u)) = g(x) + \sigma\nabla (g\circ \pi_\Mc)(x)\cdot u + \frac{\sigma^2}{2} u^\top \nabla^2 (g\circ \pi_\Mc)(x)u + \Oc(\sigma^3).
    \end{equation}
    Inserting such expansions for the terms in~\cref{eq:expansion_Q} and noting also that $|(\hat x+\sigma u) - \pi_\Mc(\hat x+\sigma u)|^2 = \Oc(\sigma^2 |u|^2)$
    we obtain
    \begin{equation}\label{eq:expansion_T}
        \begin{aligned}
            T_\sigma f(x) 
            =& f(x) + \sigma^2 (\nabla_\Mc f(x)\cdot \nabla_\Mc \log p_X(x) + \frac{1}{2}\Delta_\Mc f(x) + \frac{1}{2}\Delta (f\circ \pi_\Mc)(x)) + \Oc(\sigma^{2+r})\\
            =& f(x) + \sigma^2 (\nabla_\Mc f(x)\cdot \nabla_\Mc \log p_X(x) + \Delta_\Mc f(x)) + \Oc(\sigma^{2+r})
        \end{aligned}
    \end{equation}
    where we used that $\nabla (f\circ\pi_\Mc)|_\Mc = \nabla_\Mc f$ and $\Delta (f\circ \pi_\Mc)|_{\Mc} = \Delta_\Mc f$.

    Next let is expand $b_\sigma$. While we could make use of the above expansions, in this case there is, in fact, a more elegant way. First we have via similar expansions as above and the choice of $\phi$
    \begin{equation}\label{eq:expansion_h}
        \begin{aligned}
            h_\sigma(y) 
            =& \frac{\int \phi_\sigma(y-x(v))\gamma_\sigma(y-x(v)) p_X(x(v))\sqrt{\det G(v)}\dd v}{\int \gamma_\sigma(y-x(v)) p_X(x(v))\sqrt{\det G(v)}\dd v}\\
            =& \frac{\int \phi_\sigma(y-x)\gamma_\sigma(y-x) p_X(x)\dd \vol_\Mc(x)}{\int \gamma_\sigma(y-x) p_X(x)\dd \vol_\Mc(x)}\\
            =& \frac{|y-\hat x|^2}{\sigma^2} - (d-k) + \Oc(\rho\sigma+\sigma^3)
        \end{aligned}
    \end{equation}
    For $y= x + \sigma u$ for some $x\in \Mc$ and expanding with respect to $\sigma$ yields
    \begin{equation}\label{eq:expansion_h2}
        |y-\hat x|^2=|y-\pi_{\Mc}(y)|^2 = \sigma^2|(\id - D\pi_{\Mc}(x))u|^2 + \Oc(\sigma^3|u|^3).
    \end{equation}
    Where we note that $D\proj(x):\R^d\to T_{\hat x}\Mc$ is the orthogonal projection onto $T_{\hat x}\Mc$ (\cf~\cref{lemma:Dpi_projection}).
    Then, inserting~\cref{eq:expansion_h2} into~\cref{eq:expansion_h} and applying $P_\sigma$ together with the fact that $\dim(T_{\hat x}\Mc^\perp)=d-k$ yields for some function $b_\sigma(x) = \Oc(\sigma^2)$ and, therefore, the Taylor expansion of $b_\sigma$ reads as\footnote{}
    \begin{equation}\label{eq:b_expansion1}
        \begin{aligned}
            b_\sigma(x) = \sigma^2 B(x) + \Oc(\sigma^3).
        \end{aligned}
    \end{equation}
    Note that the third order term in the expansion~\cref{eq:expansion_h2} vanishes in expectation by symmetry of the Gaussian density leading to the above expansion of $b_\sigma$ starting at second order.
    In order to determine the coefficient $B$ of the $\sigma^2$-term instead of explicit computation we can pursue a more elegant approach. Simple computation shows that\footnote{This is another point, where the centering of $\phi$ by subtracting $d$ enters!}
    \begin{equation}
        \begin{aligned}
            h_\sigma(y) = \sigma^2\frac{\Delta q_\sigma(y)}{q_\sigma(y)}.
        \end{aligned}
    \end{equation}
    Integrating $b_\sigma = P_\sigma h_\sigma$ over $\mu_X$ against a smooth test function $\psi$ yields 
    \begin{equation}\label{eq:b_testing}
        \begin{aligned}
            \int b_\sigma(x) \psi(x) p_X(x)\dd \vol_\Mc(x)
            =& \sigma^2 \iint \frac{\Delta q_\sigma(x+z)}{q_\sigma(x+z)} \gamma_\sigma(z)\psi(x) p_X(x)\dd\vol_\Mc(x)\dd z\\
            =& \sigma^2 \int \frac{\Delta q_\sigma(y)}{q_\sigma(y)} \int \gamma_\sigma(y-x)\psi(x) p_X(x)\dd\vol_\Mc(x)\dd y\\
            =& \sigma^2 \int \Delta q_\sigma(y)Q_\sigma\psi(y)\dd y\\
            =& -\sigma^2 \int \nabla \log q_\sigma(y)\cdot\nabla (Q_\sigma\psi)(y) q_\sigma(y)\dd y.
        \end{aligned}
    \end{equation}
    Moreover, we have the following two results regarding the gradients of $\log q_\sigma$ and $Q_\sigma \psi$.
    \begin{lemma}
        $\nabla \log q_\sigma(y) = (\id - S)^{-1}\nabla_\Mc \log p_X(\pi_\Mc(y)) + \frac{\pi_\Mc(y)-y+N(y)}{\sigma^2} + \Oc(\sigma+\rho)$ where $N(y)\in T_{\hat x}\Mc^\perp$.
    \end{lemma}
    \begin{proof}
        Differentiation under the integral yields
        \begin{equation}
            \begin{aligned}
                \nabla \log q_\sigma(y) 
                =& \frac{1}{q_\sigma(y)}\int \frac{x-y}{\sigma^2} \gamma_{\sigma}(y-x)p_X(x)\dd \vol(x)\\
                =& \frac{\pi_\Mc(y)-y}{\sigma^2} + \frac{1}{q_\sigma(y)}\int \frac{x-\pi_\Mc(y)}{\sigma^2} \gamma_{\sigma}(y-x)p_X(x)\dd \vol(x).
            \end{aligned}
        \end{equation}
        In local coordinates $\frac{x-\pi_\Mc(y)}{\sigma^2} = \frac{v+\tfrac{1}{2}\2(v,v) + \Oc(|v|^3)}{\sigma^2}$. The term $\2(v,v)$ integrates to some vector $N(y)\in T_{\hat x}\Mc^\perp$.
        Using the same expansions for $\gamma_\sigma$, $p_X$ and $\dd \vol_\Mc$ as above for the remaining integral the result follows.
    \end{proof}
    \begin{lemma} $\nabla Q_\sigma\psi(y) = (\id - S)^{-1}\nabla_\Mc \psi(\pi_\Mc(y)) + \Oc(\rho\sigma+\sigma^2)$.
    \end{lemma}
    \begin{proof}
        Differentiation under the integral shows that
        \begin{equation}
            \begin{aligned}
                \nabla Q_\sigma \psi (y) 
                =& \Cov[\psi(X),\frac{X-y}{\sigma^2}\;|\;Y=y]\\
                =& \Cov[\psi(X)-\psi(\pi_\Mc(y)),\frac{X-\pi_\Mc(y)}{\sigma^2}\;|\;Y=y]
            \end{aligned}
        \end{equation}
    where we used that the covariance is invariant with respect to constant shifts.
    Using the same local coordinates and expansions as before and noting that the integrals over third order terms vanish by symmetry the result follows.
    \end{proof}
    Inserting these two lemmas into~\cref{eq:b_testing} and noting that $\nabla_\Mc \psi (\pi_\Mc(y))\in T_{\pi_\Mc(y)}\Mc$, $\frac{\pi_\Mc(y)-y+N(y)}{\sigma^2}\in T_{\pi_\Mc(y)}\Mc^\perp$ as well as that $S_{i,j} = \inner{y-\hat x}{\2(e_i,e_j)} = \Oc(\rho)$ it follows
    \begin{equation}
        \begin{aligned}
            \frac{\langle b_\sigma,\psi\rangle_{\mu_X}}{\sigma^2}
            \to& -\int \nabla_\Mc \log p_X(x) \cdot\nabla_\Mc \psi(x)p_X(x)\dd \vol(x)\\
            =& -\int \nabla_\Mc p_X(x) \cdot\nabla_\Mc \psi(x)\dd \vol(x)\\
            =& \int \Delta_\Mc p_X(x) \psi(x)\dd \vol(x)\\
            =& \int \frac{\Delta_\Mc p_X(x)}{p_X(x)} \psi(x)p_X(x)\dd \vol(x)
        \end{aligned}
    \end{equation}
    as $\sigma\to 0$. This means that 
    \begin{equation}
        \begin{aligned}
            \frac{b_\sigma}{\sigma^2}\rightharpoonup \frac{\Delta_\Mc p_X(x)}{p_X(x)}.
        \end{aligned}
    \end{equation}
    By~\cref{eq:b_expansion1} it also holds $\frac{b_\sigma}{\sigma^2}\rightarrow B$ pointwise a.e. and by dominated convergence also in $L^2$. Thus, $B(x) = \frac{\Delta_\Mc p_X(x)}{p_X(x)}$ and
    $b_\sigma = \sigma^2 \frac{\Delta_\Mc p_X}{p_X} + o(\sigma^2)$.
\end{proof}

\subsubsection{Proof of~\cref{thm:manifold}}\label{proof:manifold}
We can now prove the final convergence result for the optimal energy $\Ec_\sigma$ in the manifold case.
\begin{proof}
    By~\cref{lemma:OPs} and since $a_\sigma,a_*$ both have zero mean, we have for some $C>0$
    \begin{equation}\label{eq:final_manifold_conv1}
        \begin{aligned}
            C\sigma^2\|a_\sigma - a_*\|^2_{L^2(\mu_X)}
            \leq& \langle a_\sigma-a_*, (\id-T_\sigma)(a_\sigma - a_*)\rangle_{\mu_X}\\
            \leq& \|a_\sigma-a_*\|_{L^2(\mu_X)} \|(\id-T_\sigma)(a_\sigma - a_*)\|_{L^2(\mu_X)}
        \end{aligned}
    \end{equation}
    and therefore $C\sigma^2\|a_\sigma - a_*\|_{L^2(\mu_X)} \leq \|(\id-T_\sigma)(a_\sigma - a_*)\|_{L^2(\mu_X)}$. Moreover, 
    \begin{equation}
        \begin{aligned}
            (\id-T_\sigma)(a_\sigma - a_*)
            = b_\sigma - \lambda_\sigma (a_\sigma - a_*)  - (\id-T_\sigma)a_* - \lambda_\sigma a_*.
        \end{aligned}
    \end{equation}
    By~\cref{prop:expansions} $b_\sigma = \sigma^2 \tfrac{\Delta_\Mc p_X}{p_X} + o(\sigma^2)$ uniformly on $\Mc$.
    Moreover, using the chain rule for the Laplacian~\cite[Exercise 3.9]{grigoryan2009heat} one can easily verify, based on~\cref{eq:expansion_T}, that $(\id-T_\sigma)a_*|_\Mc = \sigma^2\frac{\Delta_\Mc p_X}{p_X} + o(\sigma^2)$ as well. Inserting into~\cref{eq:final_manifold_conv1} then yields 
    \begin{equation}
        C\sigma^2\|a_\sigma - a_*\|_{L^2(\mu_X)}
        \leq o(\sigma^2) + \lambda_\sigma\|a_\sigma - a_*\|_{L^2(\mu_X)} + \lambda_\sigma\|a_*\|_{L^2(\mu_X)}.
    \end{equation}
    Since $\tfrac{\lambda_\sigma}{\sigma^2}\to 0$, for $\sigma$ small enough we have $C\sigma^2 - \lambda_\sigma>C\sigma^2/2$ and it follows
    \begin{equation}
        \|a_\sigma - a_*\|_{L^2(\mu_X)}
        \leq 2\frac{o(\sigma^2) + \lambda_\sigma\|a_*\|_{L^2(\mu_X)}}{C\sigma^2}\to 0
    \end{equation}
    as $\sigma\to 0$. 
    
    To determine $F_\sigma|_{\Mc} = (Q_\sigma a_\sigma + h_\sigma)|_{\Mc}$ we first note that, by~\cref{eq:expansion_h} we have $h_\sigma|_\Mc = k-d + \Oc(\sigma^2)$. Secondly, we may bound
    \begin{equation}
        \begin{aligned}
            \|Q_\sigma a_\sigma - a_*\|_{L^2(\mu_X)}
            \leq \|Q_\sigma\|_{L^2(\mu_X)}\|a_\sigma - a_*\|_{L^2(\mu_X)} + \|(Q_\sigma-\id)a_*\|_{L^2(\mu_X)}.
        \end{aligned}
    \end{equation}
    We already know that the first term tends to zero by convergence of $a_\sigma$ and uniform boundedness of $\|Q_\sigma\|_{L^2(\mu_X)}$ as shown in~\cref{lemma:OPs}. The second term on the on the other hand tends to zero by the expansion of $Q_\sigma$ derived in~\cref{eq:expansion_Q} concluding the proof.
\end{proof}

\section{Helper results}
\begin{lemma}[Nonlocal Poincar\'e inequality]\label{lemma:poincare}
    Assume $p_X$ has full support, is bounded from above, and satisfies a Poincar\'e inequality. Then for every $\sigma_0>0$ there exists a constant $C_P>0$ such that for every $\sigma<\sigma_0$ and $f\in L^2(\mu_Y + \mu_X)$
    \begin{equation}
        \int |f-\bar f|^2\dd \mu_X \leq C_P \int \frac{(f(x+\sigma u) - f(x))^2}{\sigma^2}\gamma (u) p_X(x) \dd u \dd x
    \end{equation}
    where $\bar f= \int f\dd \mu_X$.
\end{lemma}
\begin{proof}
    Assume first $f\in C^\infty_c$ and without loss of generality $\bar f=0$. Define
    \begin{equation}
        \begin{aligned}
            \tilde{f}(x) = \int f(x+\sigma u)\gamma(u)\dd u.
        \end{aligned}
    \end{equation}
    We observe that by integration by parts
    \begin{equation}
        \begin{aligned}
            \nabla \tilde{f}(x) 
            = \int \frac{1}{\sigma}f(x+\sigma u)u \gamma(u)\dd u
            = \int \frac{1}{\sigma}(f(x+\sigma u)-f(x))u \gamma(u)\dd u
        \end{aligned}
    \end{equation}
    where the last equality follows from $\gamma$ having mean zero. 
    Thus by Hölder's inequality
    \begin{equation}
        \begin{aligned}
        \|\nabla \tilde f\|_{L^2(\mu_X)}^2
        \leq& \int \int |u|^2\gamma(u)\dd u \int \frac{1}{\sigma^2}(f(x+\sigma u)-f(x))^2 \gamma(u)p_X(x)\dd u\dd x\\
        =& d\iint \frac{1}{\sigma^2}(f(x+\sigma u)-f(x))^2 \gamma(u)p_X(x)\dd u\dd x.
        \end{aligned}
    \end{equation}
    Moreover, we can estimate by Jensen
    \begin{equation}
        \begin{aligned}
            \|f-\tilde f\|_{L^2(\mu_X)}^2
            =& \int \bigg(\int (f(x+\sigma u) - f(x))\gamma(u) \dd u \bigg)^2 p_X(x)\dd x\\
            \leq& \iint (f(x+\sigma u) - f(x))^2\gamma(u) p_X(x)\dd u\dd x.
        \end{aligned}
    \end{equation}
    Noting that $\int f\dd \mu_X=0$ and applying the Poincar\'e inequality of $p_X$ with Poincar\'e constant denoted as $C_P'>0$ we conclude
    \begin{equation}
        \begin{aligned}
            \|f\|_{L^2(\mu_X)}
            \leq& \|f-\tilde f\|_{L^2(\mu_X)} + \|\tilde f\|_{L^2(\mu_X)}\\
            \leq& \|f-\tilde f\|_{L^2(\mu_X)} + \|\tilde f - \int \tilde{f}\dd \mu_X\|_{L^2(\mu_X)} + \bigg|\int \tilde{f}\dd \mu_X\bigg|\\
            \leq& \|f-\tilde f\|_{L^2(\mu_X)} + \sqrt{C_P'}\|\nabla \tilde f \|_{L^2(\mu_X)} + \bigg|\int \tilde{f}\dd \mu_X\bigg|\\
            \leq& (\sigma + \sqrt{dC_P'})\bigg(\iint \frac{(f(x+\sigma u) - f(x))^2}{\sigma^2}\gamma(u) p_X(x)\dd u\dd x\bigg)^{1/2} + \bigg|\int \tilde{f}\dd \mu_X\bigg|.
        \end{aligned}
    \end{equation}
    It remains to bound the mean of $\tilde{f}$ for which we easily see that by the zero mean property of $f$ it holds
    \begin{equation}
        \int \tilde{f}\dd \mu_X 
        = \iint (f(x+\sigma u) - f(x))\gamma(u)p_X(x)\dd u\dd x.
    \end{equation}
    In total, we therefore obtain
    \begin{equation}\label{eq:poincare}
        \begin{aligned}
            \|f\|_{L^2(\mu_X)}
            \leq& (2\sigma + \sqrt{dC_P'})\bigg(\iint \frac{(f(x+\sigma u) - f(x))^2}{\sigma^2}\gamma(u) p_X(x)\dd u\dd x\bigg)^{1/2}.
        \end{aligned}
    \end{equation}
    For $f$ with non-zero mean one may simply apply~\cref{eq:poincare} to $f-\bar f$. To extend the result to $f\in L^2(\mu_Y+\mu_X)$ take an approximating sequence $(f_n)_n\in C^\infty_c$ converging to $f$ in $L^2(\mu_Y+\mu_X)$ and take the limit $n\to \infty$ in~\cref{eq:poincare}.
\end{proof}

\begin{lemma}\label{lemma:Dpi_projection}
        The linear map $D\proj(x):\R^d\to T_{\hat x}\Mc$ is the orthogonal projection onto $T_{\hat x}\Mc$.
    \end{lemma}
    \begin{proof}
        Indeed, for any curve $\gamma$ on $\Mc$, since $x(\gamma(t))= \gamma(t)$ it holds
    \begin{equation}
        \dot \gamma (0) = Dx(\hat x) \dot \gamma (0)
    \end{equation}
    and, therefore, $Dx(\hat x)|_{T_{\hat x}\Mc} = \id$. Conversely, for any $n\in T_{\hat x}\Mc^\perp$ and $\delta>0$ small enough it holds that $x(\hat x + \delta n)=\hat x$ implying 
    \begin{equation}
        0 = Dx(\hat x) n
    \end{equation}
    so that $\ker Dx(\hat x) = T_{\hat x}\Mc^\perp$.
    \end{proof}
    
\end{document}